\documentclass[10pt]{article}
\usepackage[preprint]{tmlr}
\usepackage[dvipsnames]{xcolor}
\usepackage{booktabs}
\usepackage{longtable}
\usepackage{amsmath}
\usepackage{amssymb}
\usepackage{graphicx}
\usepackage{float}
\usepackage{array}
\usepackage{etoolbox}
\usepackage{hyperref}
\newcommand{\Y}{$\checkmark$}
\newcommand{\N}{$\times$}
\newcommand{\Pt}{$\sim$}

\newif\ifreviewmode
\reviewmodefalse
\ifreviewmode
  \newcommand{\mnote}[1]{ \textcolor{BrickRed}{\textbf{[Michael: #1]}}}
\else
  \newcommand{\mnote}[1]{}
\fi
\newcommand{\MDOBenchPlot}[5]{%
  \resizebox{#1}{!}{%
    \setlength{\unitlength}{1bp}%
    \begin{picture}(#3,#4)%
      \put(0,0){\includegraphics[width=#3bp]{#2}}%
      #5%
    \end{picture}%
  }%
}

\newcommand{\MDOBenchDifficultyPlot}{%
  \MDOBenchPlot{.8\textwidth}{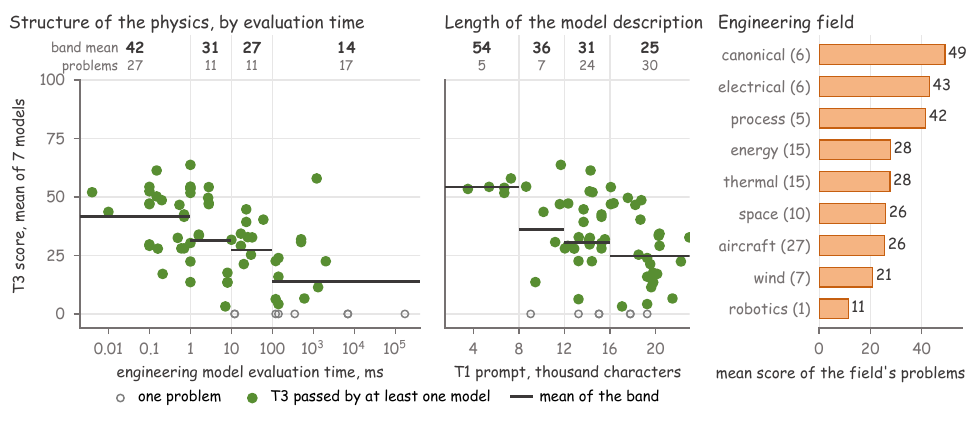}{468}{201.67}{%
    \put(5.9,58.8){\textcolor{white}{\rule{9bp}{96bp}}}%
    \put(6.4,58.8){\rotatebox{90}{\makebox[96bp][c]{%
      \sffamily\fontsize{7.2bp}{8.5bp}\selectfont T3 score, mean of 7 LLMs}}}%
    \put(128.9,6.0){\textcolor{white}{\rule{107.6bp}{8.8bp}}}%
    \put(129.6,8.4){\sffamily\fontsize{7bp}{8.2bp}\selectfont T3 passed by at least one LLM}%
  }%
}

\newcommand{\MDOBenchAgentPlot}{%
  \MDOBenchPlot{0.85\textwidth}{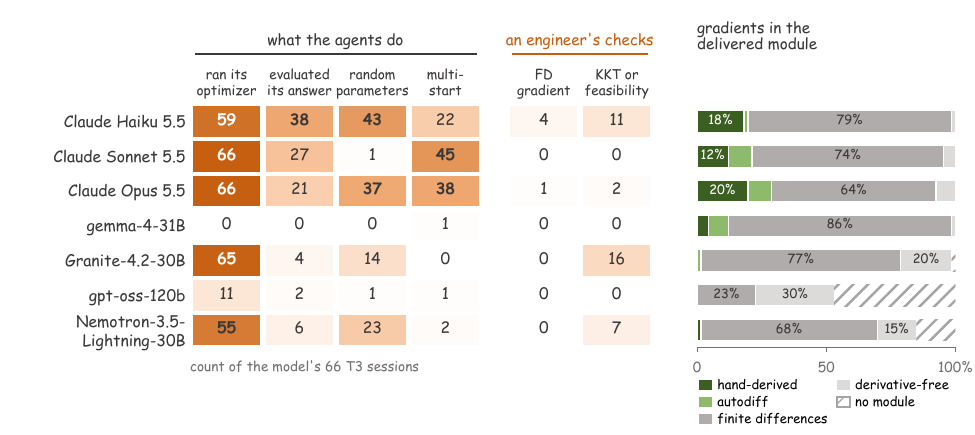}{468}{208.47}{%
    \put(90.5,26.6){\textcolor{white}{\rule{111.5bp}{8.6bp}}}%
    \put(91.3,29.4){\color[gray]{0.35}\sffamily\fontsize{6.5bp}{7.8bp}\selectfont
      count of the LLM's 66 T3 sessions}%
  }%
}

\newcommand{\MDOBenchEfficiencyPlot}{%
  \MDOBenchPlot{.75\textwidth}{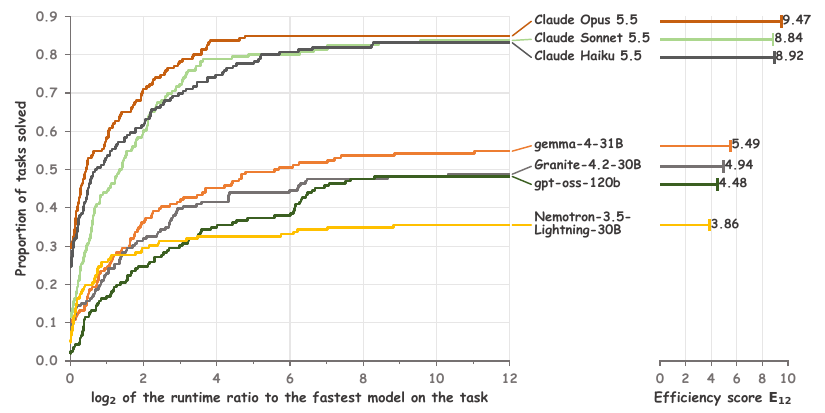}{396}{198}{%
    \put(42.8,1.9){\textcolor{white}{\rule{192.5bp}{9.4bp}}}%
    \put(42.8,5){\makebox[192.5bp][c]{\sffamily\bfseries\fontsize{6.6bp}{8bp}\selectfont
      \(\log_2\) runtime ratio to the fastest passing code}}%
  }%
}

\let\MDOBenchDiagramIncludeGraphics\includegraphics
\newcommand{\MDOBenchSuiteDiagram}{%
  \begingroup
  \let\includegraphics\MDOBenchDiagramIncludeGraphics
  \MDOBenchPlot{.8\textwidth}{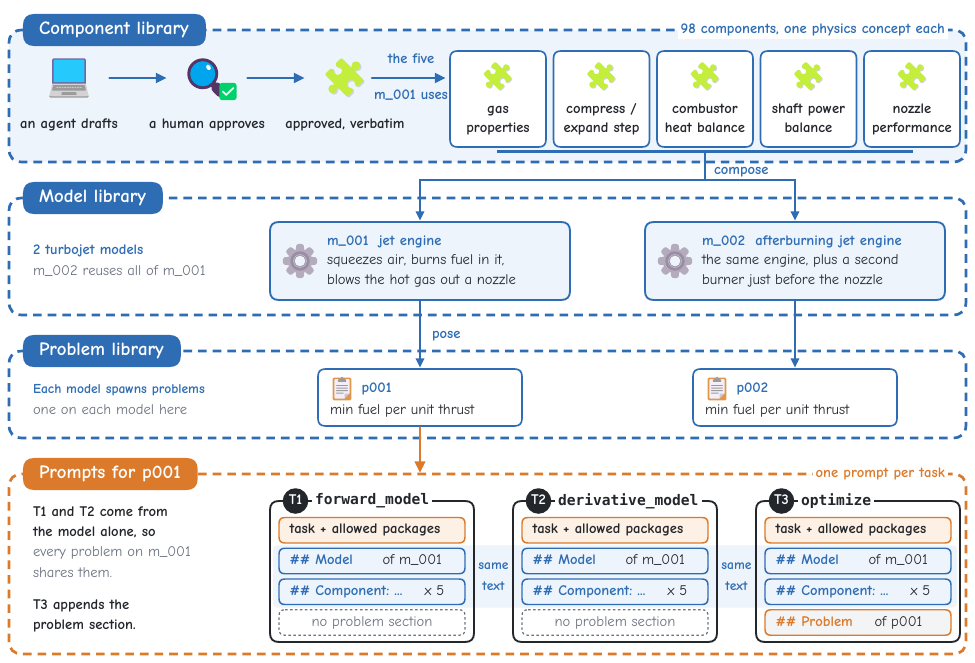}{468}{318.24}{%
    \put(64.9,298.6){\textcolor[rgb]{0.180392,0.427451,0.705882}{\rule{29.2bp}{9.8bp}}}%
    \put(65.64,301.64){\color{white}%
      \IfFileExists{OT1ComicNeue-TLF.fd}{\fontencoding{OT1}\fontfamily{ComicNeue-TLF}}{\sffamily}%
      \bfseries\fontsize{9bp}{10bp}\selectfont library}%
  }%
  \endgroup
}

\AtBeginEnvironment{table}{\setlength{\abovecaptionskip}{2pt}\setlength{\belowcaptionskip}{8pt}}

\def\month{MM}  %
\def\year{YYYY} %
\def\openreview{\url{https://openreview.net/forum?id=XXXX}} %

\title{MDOBench: A Coding Benchmark for Multidisciplinary Design Optimization}
\author{\name Tianyang Huang \email tih009@ucsd.edu \\
      \addr Data Science, UC San Diego
      \AND
      \name Michael Warner \email mwarner@ucsd.edu \\
      \addr MAE, UC San Diego \\
      \AND
      \name John T. Hwang \email jhwang@ucsd.edu \\
      \addr MAE, UC San Diego}

\begin{document}

\ifreviewmode
  \InputIfFileExists{review_notes}{}{}
\fi

\maketitle
\begin{abstract}
        Multidisciplinary design optimization (MDO) applies numerical optimization to engineering design problems that involve multiple disciplines. MDO problems with moderate to large numbers of design variables are solved using gradient-based MDO workflows. Implementing these workflows requires coding three components: the primal model mapping design variables to the objective and constraints, the derivative model computing the objective gradient and constraint Jacobian, and the overall MDO solution algorithm. Large language models (LLMs) can help reduce this implementation effort, which is a critical bottleneck in the use of these methods. However, no existing benchmark tests LLMs on their ability to implement and solve a broad suite of moderate- to high-dimensional MDO problems. We introduce MDOBench, a benchmark consisting of 66 MDO problems with an LLM-free harness that evaluates submissions using reference implementations that draw on open-source MDO codebases and the engineering literature. The primal model and derivative model are checked against the reference implementations, and candidate MDO solutions are checked by testing the first-order necessary conditions using reference-implementation gradients, circumventing the need for full lists of local minimizers. The problem suite has a modular design in which 98 human-verified reusable components compose to form 50 models that in turn yield the 66 optimization problems. We propose two scores: a leaderboard score based on task completion and runtime of generated code relative to the reference and an efficiency score comparing runtime relative to the fastest correct generated submission using a Dolan--Mor\'e performance profile. The highest coding-agent leaderboard score on the optimization tasks was 64.7 out of 100. With the paper, we release the harness, the problem suite, and a review website. \footnote{An LLM assisted with the writing of this paper, harness code, and artifacts in the benchmark. Each agent-drafted component was reviewed and approved by a human before use. All ideas, methods, claims, and results belong to the authors.}
\end{abstract}

\begin{figure}[t]
\centering
\includegraphics[width=.8\textwidth]{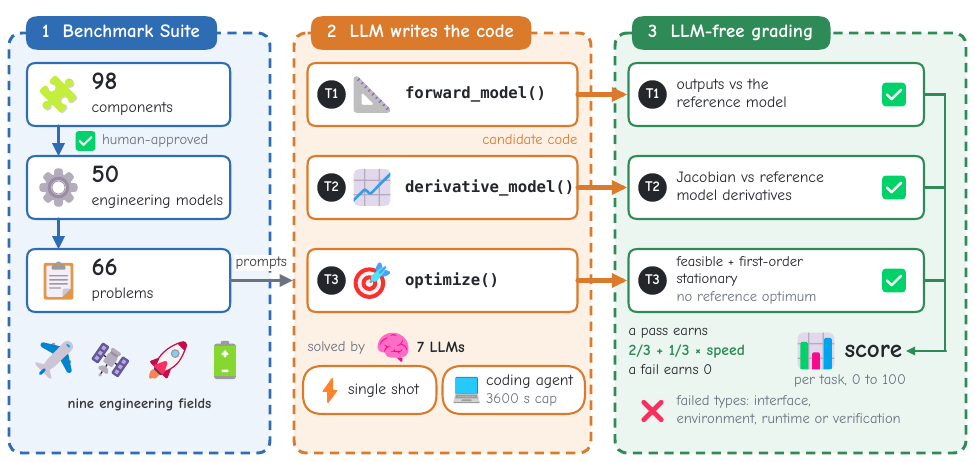}
\caption{MDOBench tests AI systems on engineering design optimization tasks in Python. Human-reviewed components compose into trusted models, on which the problems are posed; an AI system writes one Python function for each of three tasks; and an LLM-free harness checks each function. A correct submission earns $2/3+1/3\times \text{speed}$, where $\text{speed} \in [0, 1]$ is based on runtime relative to the reference. The leaderboard uses T3 scores (optimization, end-to-end) as the headline.}
\label{fig:overview}
\end{figure}

\section{Introduction}
\label{sec:introduction}
Artificial intelligence (AI) is used across computational science and engineering \citep{wang2023scientific}, increasingly through agentic systems \citep{lu2024aiscientist,yamada2025aiscientistv2,schmidgall2025agentlab,gottweis2025coscientist}. In engineering design optimization, agents are being used to build surrogate models \citep{llmcae}, write and run analysis code, formulate optimization problems \citep{engiagent}, and assemble simulation workflows \citep{mdoagent,pufibara}.

Multidisciplinary design optimization (MDO) applies numerical optimization to engineering design problems that involve multiple disciplines \citep{martinsning,martinslambe2013,sobieskihaftka1997}. While MDO emerged in the context of aircraft design \citep{martinsning}, its applications extend far beyond aircraft, including full-vehicle automotive design \citep{kodiyalam2004vehicle}; naval hull design \citep{peri2003naval}; launch vehicles \citep{balesdent2012launch}; wind turbines \citep{ningpetch2016wind}; structural and energy cost trade-offs in buildings \citep{flager2009building}; electrical machines with coupled electromagnetic, thermal, and structural analyses \citep{lei2017machines}; satellite design and operation \citep{hwang2014cadre}; and control co-design of dynamic systems \citep{allisonherber2014dynamic}.

In prior work, AI has been integrated into MDO and, more broadly, into engineering design optimization through three approaches. One approach uses LLMs or AI agents to generate designs that are then assessed through simulation \citep{shapebench,frontiereng}. A second approach uses the LLM to orchestrate the design loop with existing CAD and CAE tools and a general-purpose optimizer, as in a conventional simulation-based design optimization workflow \citep{mdoagent}. A third approach formulates optimization problems from natural language \citep{nl4opt,optiagentbench} and translates those formulations into code that calls existing solvers \citep{optimus,chainofexperts}.

Agentic AI could reduce the time and effort required to implement gradient-based MDO workflows, lowering a significant barrier to their broader adoption \citep{openmdao}. For MDO problems with moderately large numbers of continuous design variables (dozens or more) and costly primal model evaluations, gradient-based optimization is often the only practical option \citep{martinsning}. In addition to the primal model, these algorithms require a derivative model that computes the objective gradient and constraint Jacobian with respect to design variables. Implementing an accurate and efficient derivative model (one that avoids truncation and round-off errors) can be demanding, especially when the disciplines are coupled \citep{martinsning}. The MDO architecture (i.e., the optimization problem formulation) is an important, problem-dependent choice that can have a large effect on runtime and memory requirements. For instance, MDO architectures that treat coupling targets or disciplinary states as optimization variables and impose consistency or governing-equation constraints, respectively, can avoid repeatedly solving the coupled primal model and reduce runtime \citep{martinsning}. For large, sparse optimization problems, distributed MDO architectures can reduce runtime through parallel execution \citep{martinslambe2013} or lower peak memory by solving smaller subproblems, for example with block coordinate descent \citep{orndorff2025distributed,orndorff2026distributed}. To implement a gradient-based MDO workflow effectively, an LLM must produce correct code and make efficient implementation choices for the primal model, derivative model, and MDO architecture.

This paper presents MDOBench, a coding benchmark for multidisciplinary design optimization. The benchmark evaluates whether LLMs can implement the three core components of a gradient-based MDO workflow and measures the runtime of correct implementations. \textbf{Task 1 (T1)} is to implement the primal model that maps design variables to the objective and constraints. \textbf{Task 2 (T2)} is to implement the derivative model that computes the objective gradient and constraint Jacobian. \textbf{Task 3 (T3)} is to implement the optimizer that seeks a feasible local minimizer from a starting design. Each task is tested independently of the others so that errors do not cascade across tasks and each implementation can be tailored to its task. T1 and T2 are checked against their corresponding reference implementations, and T3 is tested against the first-order necessary conditions for local optimality using reference-implementation gradients at the candidate design.

\section{Related Work}
\label{sec:relwork}
This section reviews previously proposed science and engineering benchmarks, optimization-specific benchmarks, and relevant science and engineering agents. We compare these benchmarks and agents to MDOBench across five properties (Table~\ref{tab:relwork}).

\begin{table}[ht]
\caption{Comparison of MDOBench to related benchmarks and agents across five properties. \textbf{Physics code}: the LLM writes the physics code rather than calling provided solvers. \textbf{Derivative code}: a derivative model is graded. \textbf{Reference-free}: an optimization is graded without a reference optimum . \textbf{Simulation}: problems that use physics-based simulation. \textbf{LLM-free}: no language model is used in the scoring process. \Y{} yes, \Pt{} partial, \N{} no.}
\label{tab:relwork}
\centering
\small
\setlength{\tabcolsep}{4pt}
\begin{tabular}{@{}lccccc@{}}
\toprule
 & Physics & Derivative & Reference-free & Simulation & LLM-free \\
 & code & code & & & \\
\midrule
\multicolumn{6}{@{}l}{\textit{Science and engineering benchmarks}} \\
SciCode \citep{scicode}                 & \Y  & \N & \N  & \Y  & \Y \\
FEM-Bench \citep{fembench}              & \Y  & \N & \N  & \Y  & \Y \\
CFDLLMBench \citep{cfdllmbench}         & \Y  & \N & \N  & \Y  & \Y \\
MooseBench \citep{moosebench}           & \Pt & \N & \N  & \Y  & \Y \\
EngiBench-LLM \citep{engibench_llm}     & \N  & \N & \N  & \N  & \Pt \\
TPS-CalcBench \citep{tpscalcbench}      & \N  & \N & \N  & \N  & \N \\
EngiBench \citep{engibench}             & \N  & \N & \N  & \Y  & \Y \\
\midrule
\multicolumn{6}{@{}l}{\textit{Optimization-specific benchmarks}} \\
ConstraintBench \citep{constraintbench} & \N  & \N & \N  & \N  & \Y \\
FrontierOR \citep{frontieror}           & \N  & \N & \N  & \N  & \Y \\
OptiVerse \citep{optiverse}             & \N  & \N & \N  & \N  & \N \\
ModelEquivBench \citep{modelequivbench} & \N  & \N & \N  & \N  & \Y \\
HeuriGym \citep{heurigym}               & \N  & \N & \N  & \N  & \Y \\
NL4Opt \citep{nl4opt}              & \N  & \N & \N  & \N  & \Y \\
Frontier-Eng \citep{frontiereng}        & \N  & \N & \Y  & \Y  & \Y \\
EngiAgent \citep{engiagent}             & \N  & \N & \Pt & \Pt & \Pt \\
ShapeBench \citep{shapebench}           & \N  & \N & \Y  & \Y  & \Y \\
BOCoDe \citep{bocode}                   & \N  & \N & \Y  & \Y  & \Y \\
Opti-Agent-Bench \citep{optiagentbench} & \N  & \N & \N  & \N  & \N \\
\midrule
\multicolumn{6}{@{}l}{\textit{Science and engineering agents}} \\
MDOAgent \citep{mdoagent}               & \N  & \N & \Pt & \Y  & \N \\
EngiAI \citep{engiai}                   & \N  & \N & \N  & \Y  & \Y \\
\midrule
\textbf{MDOBench} (this work)           & \Y  & \Y & \Y  & \Y  & \Y \\
\bottomrule
\end{tabular}
\end{table}

\textbf{Science and engineering benchmarks.} A number of existing benchmarks grade LLM-written scientific code \citep{scicode, fembench, cfdllmbench, moosebench}. However, none of these science and engineering benchmarks grades a model that computes the derivatives of the objective and constraints with respect to design variables, and all require a reference implementation or solution.

\textbf{Optimization-specific benchmarks.} Existing optimization-specific benchmarks primarily grade submissions using a reference solver \citep{constraintbench,frontieror}, a reference value \citep{optimus,chainofexperts,optiverse,oragentbench,heurigym}, or a reference formulation \citep{nl4opt, modelequivbench}. Relying on these references can limit the diversity of problems in the suite. Others measure improvement over a starting point \citep{frontiereng} or compare optimizers under fixed evaluation budgets \citep{shapebench,bocode}. In contrast, MDOBench uses Karush--Kuhn--Tucker (KKT) conditions to verify a returned design using gradients from the reference model, so that grading can proceed without a reference optimum or a reference optimization implementation, thus allowing the benchmark to include a broader range of test problems. 

\textbf{Science and engineering agents.} Engineering agents mostly orchestrate trusted, human-written tools. MDOAgent drives CAD and finite-element tools with optimizers such as genetic algorithms, particle swarm, and Bayesian optimization \citep{mdoagent}, tool-connected agents carry out engineering design workflows \citep{engiai}, and simulation agents set up and run molecular-dynamics and Modelica models \citep{mdgym,pufibara}. When asked to write code, the agent only writes one artifact, such as an optimization model handed to an external solver \citep{engiagent}, or a reduced-order solver adapted from a human-written template \citep{llmcae}. In MDOBench, we ask LLMs to implement the full optimization algorithm end-to-end from scratch in both single-shot and coding-agent settings.

\section{MDOBench}
\subsection{The suite}
\label{sec:suite}

\begin{figure}[ht]
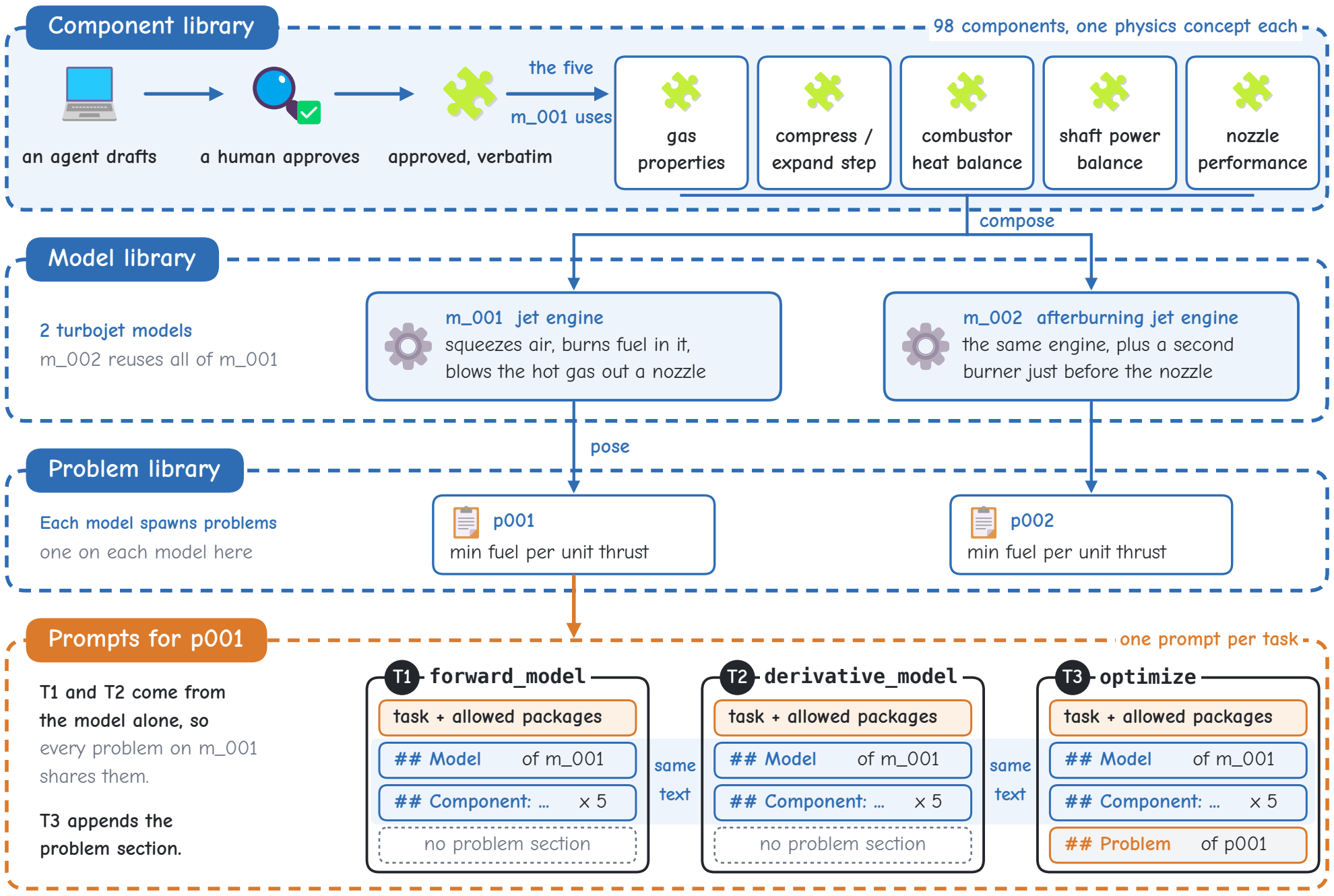

\centering
\MDOBenchSuiteDiagram
\caption{Modular suite construction illustrated with the turbojet cycle engineering system \citep{hendricks2019pycycle}. It provides two models that share five components: a jet engine and an afterburning variant ($\texttt{m\_002}$ inherits an additional component not shown in the figure). Each model can spawn multiple T3 tasks. The prompt is constructed via modular composition of the Markdown descriptions of the components.}
\label{fig:prompt}
\end{figure}

The suite is constructed in four layers using a modular approach, as shown in Figure~\ref{fig:prompt}. 
The first layer is a library of reusable human-reviewed components, where each component represents a single physics or engineering concept. 
A Markdown description of each component is drafted by AI based on an open-source reference and approved by a human expert. 
Components are assembled to form models. Each model yields one T1 task and one T2 task and can support multiple optimization problems, each yielding a T3 task.
Task prompts follow a fixed structure: task description, allowed packages, model description, and variable tables. The T3 prompt additionally states the optimization problem's objective, constraints, and design variables.

Figure~\ref{fig:prompt} illustrates this modular problem suite using a turbojet cycle example adapted from the pyCycle package \citep{hendricks2019pycycle}. From a common set of components, we form two models: one for a conventional jet engine and another for an afterburning jet engine. The models share five components: the gas properties \citep{mcbride2002nasa9, grimech30}, a compression or expansion step, the combustor heat balance, the shaft power balance, and the nozzle performance. The afterburning model reuses all five and adds one of its own, the afterburner heat balance. Each model leads to one optimization problem in the suite, minimizing fuel burn per unit thrust (TSFC) subject to a minimum thrust requirement. Each model therefore yields one T1, one T2, and one T3 task.

The suite holds 66 problems on 50 trusted models. The models are multi-labeled across nine engineering fields: aircraft (21), thermal (11), energy (10), space (7), canonical MDO (5), electrical (4), process (4), wind (4), and robotics (1). For each model, the reference implementation is verified against either the original code in the open-source package from which the model is obtained or the underlying engineering formulation. Appendix~\ref{app:suite} details the sources of the suite.

To prevent LLMs from relying on memorized solutions, every T3 task (except for one on propane \citep{padula1996mdotestsuite}) is parameterized by sampling one or more parameters $\pm 20\%$ around their posed values, ensuring the optimal solution differs from any published solution. For contamination monitoring, the suite carries a canary string (Appendix~\ref{app:suite}).

\subsection{Task Interfaces and Scoring}
\label{sec:contract}

Each of T1, T2, and T3 is prompted on its own for a single exported Python function and graded without access to the outputs of the other two. T1 exports \texttt{forward\_model(parameters, inputs)} and returns a dictionary of named outputs. T2 exports \texttt{derivative\_model(parameters, inputs)} and returns one Jacobian block for every output--input pair. T3 exports \texttt{optimize(parameters, inputs)}, receives every design variable and parameter with a starting value and possible range, and returns the free design variables as a dictionary keyed by name. A submission with an incorrect signature scores 0 on the task.
  
\label{sec:scoring}
\textbf{Leaderboard Score.} A passing attempt earns $2/3$ for correctness and up to the remaining $1/3$ based on its runtime relative to a reference time. Let $a_{m,d,p,t} = 1$ when attempt $d$ of LLM $m$ at task $t$ of problem $p$ is correct, and $a_{m,d,p,t} = 0$ otherwise.  We compute the speed credit by comparing the runtime $t_{\mathrm{cand}}$ of the submitted implementation with a reference time built from $\tau_p$, the runtime of one call to the reference primal model of problem $p$. For T1 and T2 respectively, $t_{\mathrm{ref}} = \tau_p$, timed per \texttt{forward\_model()} or \texttt{derivative\_model()} call. For T3, $t_{\mathrm{ref}} = 100\,\tau_{p}$ timed over one \texttt{optimize()} call, so that the T3 reference is the cost of a hundred evaluations of the reference primal model. The speed credit
\[
\sigma = \frac{\log_2 \operatorname{clip}\!\left( t_{\mathrm{ref}} / t_{\mathrm{cand}},\; 1/K,\; K \right) + \log_2 K}{2 \log_2 K}, \qquad K = 32,
\]
is $1/2$ at the reference time, 1 at $32\times$ faster or more, and 0 at $32\times$ slower or more. Over the $|P| = 66$ problems for T3 and $|P| = 50$ for T1 and T2 and the $k$ attempts of candidate LLM $m$, the score of task $t$ is
\[
S_{m,t} = \frac{100}{k\,|P|} \sum_{d=1}^{k} \sum_{p \in P} a_{m,d,p,t} \left( \tfrac{2}{3} + \tfrac{1}{3}\, \sigma_{m,d,p,t} \right),
\]
which lies between 0 and 100.

\textbf{Efficiency Score.} An additional efficiency score is calculated using the integral of the Dolan--Mor\'e performance profile \citep{dolanmore2002} of runtime over the 166 tasks $J$ (50 T1, 50 T2, and 66 T3). For LLM $s$ and task $j$, $t_{s,j}$ is the shortest runtime among LLM $s$'s passing attempts on task $j$, timed in the grading environment, and $t_{s,j} = \infty$ when no attempt passes. Each runtime is normalized by the fastest solve of the task over the set $S$ of the seven LLMs, and the efficiency score $E_{12}$ integrates the profile up to $\log_2 r_{s,j} = 12$, a runtime $2^{12}$ times the fastest:
\[
r_{s,j} = \frac{t_{s,j}}{\min_{s' \in S} t_{s',j}}, \qquad
\rho_s(x) = \frac{1}{|J|}\,\bigl|\{\, j \in J : \log_2 r_{s,j} \le x \,\}\bigr|, \qquad
E_{12} = \int_0^{12} \rho_s(x)\, dx.
\]
If no LLM has a passing attempt on task $j$, we set $r_{s,j} = \infty$ for every LLM $s$. Here, $\rho_s(0)$ is the share of tasks on which LLM $s$ is the fastest and $\rho_s(12)$ the share it passes within $2^{12}$ times the fastest runtime, so $E_{12} = \frac{1}{|J|} \sum_{j:\, \log_2 r_{s,j} \le 12} \left( 12 - \log_2 r_{s,j} \right)$ lies between 0 and 12.

\subsection{Grading harness}
\subsubsection{Verification of each task}
\label{sec:primitives}
Each task is scored using one primitive. T1 scores the candidate's primal model using a trusted reference implementation, output by output, at design points inside the model's valid physical range, within per-problem tolerances. T2 compares the candidate's derivative model to the trusted model's derivatives at the same design points (Section~\ref{sec:derivatives}). T3 is only scored by the first-order optimality check (Section~\ref{sec:kkt}). 

For each problem, the three tasks are prompted independently. The candidate reads the T1 prompt and provides its T1 submission in one session and attempts T2 in another session, where no context or results from previous sessions will be carried over. Similarly, the three tasks are graded independently. For instance, a candidate's T3 solution is scored using reference T2 gradients, so a candidate can still receive credit for a correct T3 even if it fails T2.

\subsubsection{Derivative model verification}
\label{sec:derivatives}

A candidate's submission for the derivative model (T2) is graded against the reference derivative implementation. If a separate derivative implementation is not available, the harness uses a finite-difference approximation of the reference primal model, taken at a step tailored to the problem ($10^{-6}$ on most of the suite, between $10^{-8}$ and $10^{-2}$ where a model's numerical noise floor requires it, using central differences when both perturbations are within bounds and one-sided differences when a central perturbation would fall outside the bounds). The candidate's derivative blocks are compared against the reference Jacobian within tolerances set for each problem. A block that is missing or has the wrong number of elements fails at the interface. When a block has the right number of elements but is in a flattened shape, the grading harness reshapes the block to the right shape. We only evaluate returned derivatives numerically, giving the candidates full freedom in implementation, including using automatic differentiation. %

\subsubsection{First-order optimality conditions}
\label{sec:kkt}
Every problem's optimization task is posed as
\[ \min_{x \in \mathbb{R}^n} f(x) \quad \text{subject to} \quad h(x) = 0,\; g(x) \le 0,\; l \le x \le u, \]
where $f$, $g$, $h$, and their gradients are supplied by the trusted derivative model. The candidate's \texttt{optimize()} function returns a design $x^\star$, at which the harness evaluates the trusted model; a sign guard minimizes $-f$ on the models posed as maximization. We grade T3 on the first-order necessary conditions for optimality (the KKT conditions). To rule out hard-coded answers where the candidate derives the solution instead of driving an optimizer, we uniformly randomly sample three sets of parameters in the range disclosed in the prompt. In order to receive credit, the candidate's \texttt{optimize()} needs to have $s_\mathrm{feas}\,s_\mathrm{stat} = 1$ for all three sampled parameter sets. 

\textbf{Feasibility and the active set.} The feasibility residual stacks the violated inequalities and the equalities,
\[ r_{\mathrm{feas}} = \left\| \begin{bmatrix} \max\left(g(x^\star), 0\right) \\ h(x^\star) \end{bmatrix} \right\|_2, \]
with every row in the reference's normalized constraint units. For each design variable $x_k$ with $l_k\leq x_k\leq u_k$, out-of-bounds violations are checked as inequality constraints using $(x_k-u_k)/(u_k-l_k) \le 0$ and $(l_k-x_k)/(u_k-l_k) \le 0$ and enter $r_{\mathrm{feas}}$ like a row of $g$ with a tolerance of $10^{-4}$. The active set is $A = \{\, i : g_i(x^\star) \ge -\varepsilon_{\mathrm{act}} \,\}$. The reference solvers are required to converge to a feasibility tolerance of $\varepsilon_{\mathrm{act}} = 3\%$ on 58 of the 66 problems, and between $10^{-3}$ and $4 \times 10^{-2}$ on the other eight where the problem set-up calls for it. 

\textbf{Stationarity.} The stationarity residual is the part of the objective gradient that the active constraint gradients cannot balance, minimized over the multipliers $\lambda$ of the equalities and $\mu_A$ of the active inequalities:
\[ r_{\mathrm{stat}} = \min_{\lambda,\; \mu_A \ge 0} \left\| \nabla f(x^\star) + J_h(x^\star)^{\!\top} \lambda + J_{g_A}(x^\star)^{\!\top} \mu_A \right\|_2. \]
Dual feasibility is enforced by $\mu_A \ge 0$; complementary slackness is enforced up to the activity tolerance by assigning zero multipliers to the inactive inequality constraints.

\textbf{Tolerances and score.} A design passes when $r_{\mathrm{feas}} \le \varepsilon_{\mathrm{feas}}$ and $r_{\mathrm{stat}} \le \varepsilon_{\mathrm{stat}}$, with $\varepsilon_{\mathrm{feas}} = 10^{-4}$ in normalized constraint units. The stationarity tolerance uses no reference optimum: with $r_{\mathrm{base}}$ the residual at the recorded starting design, $\varepsilon_{\mathrm{stat}} = \min(r_{\mathrm{base}}/100,\, 10^{-3})$ with a floor of $10^{-7}$, which is $10^{-3}$ on 57 problems and $r_{\mathrm{base}}/100$ on 9. Beyond each tolerance the credit falls off, $s_{\mathrm{feas}}$ linearly to 0 at $100\,\varepsilon_{\mathrm{feas}}$ and $s_{\mathrm{stat}}$ log-linearly to 0 at $100\,\varepsilon_{\mathrm{stat}}$, and the T3 score is $s_{\mathrm{feas}}\, s_{\mathrm{stat}}$.

\textbf{Control study.} In order to validate the KKT grading harness, we conduct a control study, scoring the recorded starting design, the reference design, their midpoint, and the reference moved along three random directions by 0.1\%, 1\% and 10\% of the box range. The reference design, depending on the problem, is acquired either by running a published optimizer (e.g., SLSQP) from the same starting point or directly using the optimum reported in the original open-source package. The check separates the designs as intended: every reference design passes, no starting design passes, and only one midpoint passes. Fewer design points pass the check as they move away from the reference design. Each problem uses a fixed set of sampled parameters as a hidden test set, and we verify that the check still passes in full at the reference design points under those parameters.

\section{Results}
\label{sec:results}

\subsection{Experimental setup}
The sweep covers four open-weight LLMs run using an academic cluster and three closed-source LLMs run via paid sessions. Inference for the open-weight LLMs uses vLLM \citep{vllm} on two Nvidia H100 GPUs (80 GiB each), with temperature $T = 1$ throughout. We evaluate each LLM in a single-shot setting with three attempts per task ($k=3$) and in a coding-agent setting. In the coding-agent setting, each LLM uses a coding-agent harness with no internet search or outside-sandbox access and gets one 3600\,s session per task. Each response to a task is graded for correctness using 4 cores of an Intel Xeon Platinum 8468 (48 cores in total) with 32 GiB of memory, and timed using 2 cores of the same CPU and 96 GiB of memory. The candidates are allowed to use a provided list of packages, which includes automatic differentiation libraries. Details of environment dependencies can be found in Appendix~\ref{app:sweep}.

\begin{table}[ht]
\centering
\caption{MDOBench leaderboard: the T3 score of each model (Section~\ref{sec:scoring}), from 0 to 100. A passing attempt earns $2/3$ plus up to $1/3$ for speed; a failing attempt, an undelivered one, or one that takes more than 4\,h to grade earns 0. Single shot is the mean over $k=3$ draws. In the coding-agent setting, each model gets each task as one 3600\,s sandboxed session in the coding agent listed in Table~\ref{tab:agents}. Solved is the number of the 66 problems the model solves: a T3 answer counts only if its design passes the first-order check at all three sampled parameter sets, with no partial credit; single shot gives the mean over the $k=3$ draws. The T1 and T2 scores are in Table~\ref{tab:t1t2}.}
\label{tab:leaderboard}
\begin{tabular}{l rr rr}
\toprule
& \multicolumn{2}{c}{Single shot ($k=3$)} & \multicolumn{2}{c}{Coding agent} \\
\cmidrule(lr){2-3}\cmidrule(lr){4-5}
Model & T3 score & Solved & T3 score & Solved \\
\midrule
Claude Haiku 5.5 & \textbf{53.4} & 47.0/66 & 52.0 & 45/66 \\
Claude Sonnet 5.5 & 50.6 & 44.7/66 & 52.0 & 45/66 \\
Claude Opus 5.5 & 50.0 & 43.3/66 & \textbf{64.7} & 55/66 \\
gemma-4-31B & 20.4 & 17.7/66 & 19.5 & 17/66 \\
Granite-4.2-30B & 19.2 & 17.0/66 & 19.1 & 17/66 \\
gpt-oss-120b & 13.9 & 12.3/66 & 6.3 & 5/66 \\
Nemotron-3.5-Lightning-30B & 4.7 & 4.0/66 & 11.1 & 10/66 \\
\bottomrule
\end{tabular}
\end{table}

Table \ref{tab:leaderboard} uses T3 scores alone as the headline, as we ultimately want to evaluate LLMs on their ability to write code that solves optimization problems. In single shot, Claude Haiku 5.5 is the best-performing LLM; however, in the coding-agent setting, Claude Opus 5.5 leads with a score of 64.7, solving 55 of 66 problems correctly, with plenty of room to improve on efficiency. Currently there are only three T3 problems where some LLMs receive full speed credit. The following sections provide further analysis.

\subsection{Comparison to other benchmarks}
\label{sec:orthogonal}
\begin{figure}[ht]
\centering
\includegraphics[width=.8\textwidth]{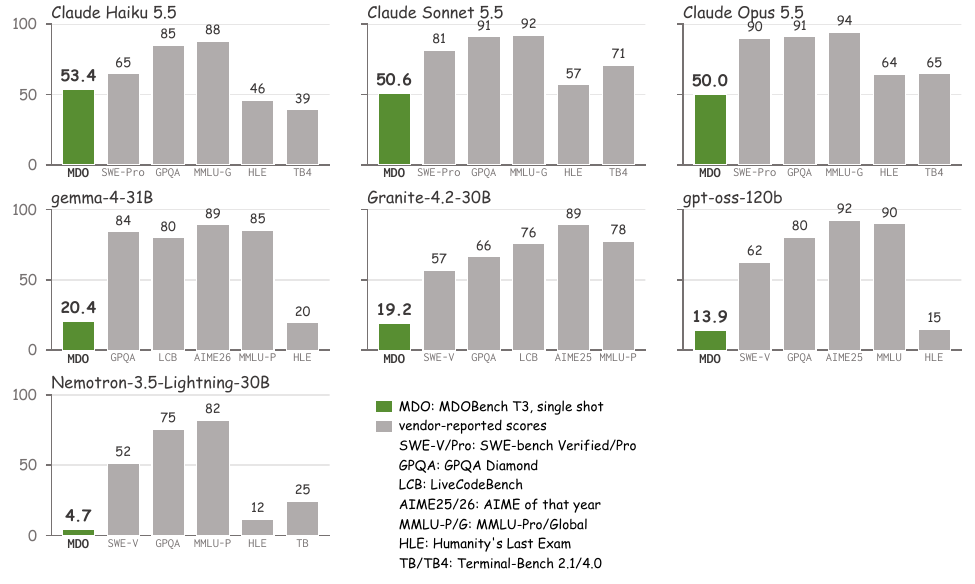}
\caption{MDOBench beside widely cited benchmarks, one panel per LLM in leaderboard order. The displayed MDOBench score is the single-shot T3 score (Table~\ref{tab:leaderboard}) while the other five are vendor-reported scores pulled from model cards. Variants within one family are treated as a single benchmark (e.g., SWE-Bench Verified and SWE-Bench Pro).}
\label{fig:benchmarks}
\end{figure}
Figure~\ref{fig:benchmarks} places each LLM's MDOBench score beside its own reported scores on widely cited benchmarks in math, coding, and science. On MDOBench, scores are across the board lower than those on GPQA Diamond~\citep{rein2024gpqa}, AIME~\citep{maa2026aime}, LiveCodeBench~\citep{jain2025livecodebench}, MMLU~\citep{hendrycks2021mmlu} and SWE-bench~\citep{jimenez2024swebench}.

Following benchmark agreement testing~\citep{perlitz2024benchbench}, we compare MDOBench's ordering of the LLMs with each benchmark's ordering by Kendall's $\tau$, for LLMs with reported scores on that benchmark, with an exact permutation test. Among the benchmarks reported by at least five of the seven LLMs, MDOBench orders the LLMs most like Humanity's Last Exam~\citep{cais2026hle} ($\tau = 0.60$, six LLMs, $p = 0.068$), GPQA Diamond ($\tau = 0.59$, seven LLMs, $p = 0.047$) and SWE-bench ($\tau = 0.47$, six LLMs, $p = 0.14$).

\subsection{Problem characteristics and T3 scores}
\label{sec:difficulty}
\begin{figure}[ht]
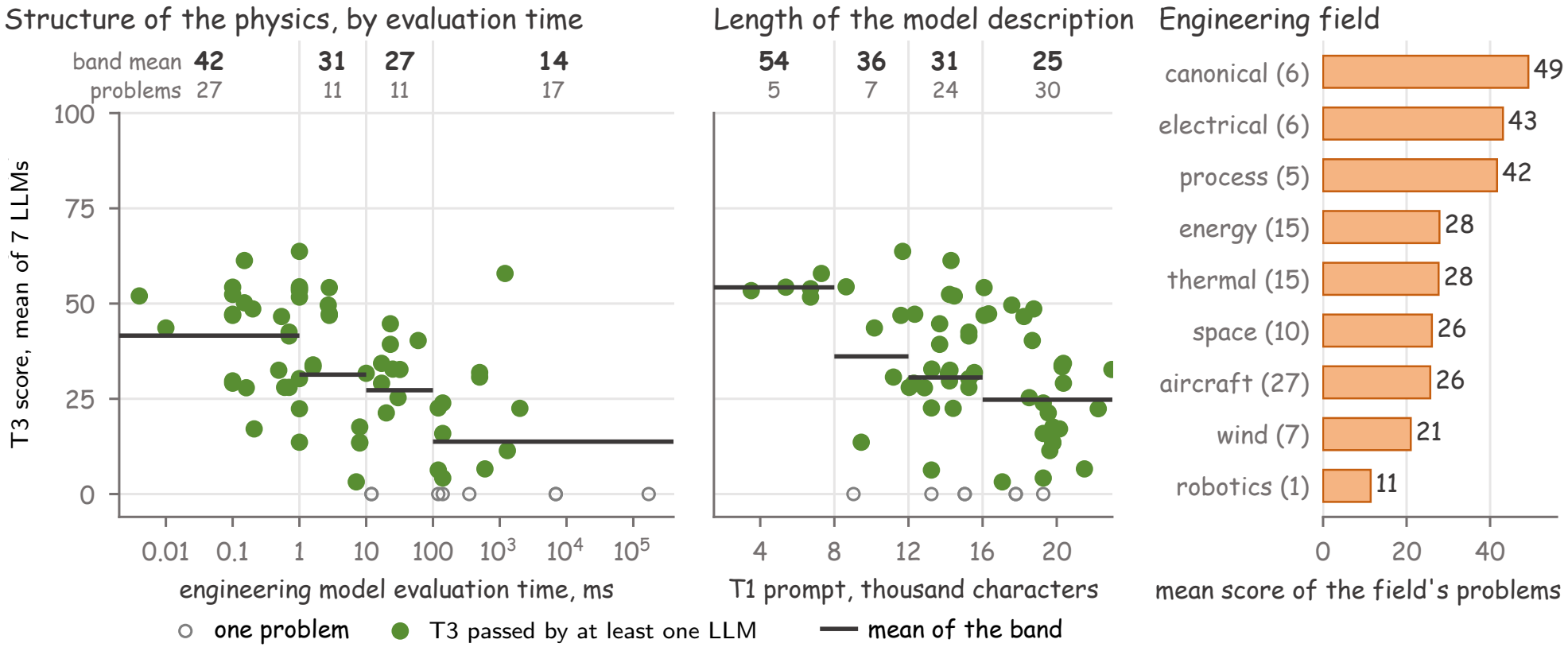

\centering
\MDOBenchDifficultyPlot
\caption{Single-shot score grouped by problem property. Each dot is the mean over all 7 LLMs on one problem. Each bar is the mean score over the 7 LLMs for the problems in the group. Left: the x-axis is the evaluation time of the trusted primal model. Middle: length of the T1 prompt, an indication of the amount of physics context. Right: single-shot scores grouped by engineering field. Currently, each problem crosses at most two fields.}
\label{fig:difficulty}
\end{figure}
To analyze the factors impacting the scores, we use Spearman's rank correlation $\rho$ over the 66 problems, between one feature of the problem and the problem's average single-shot T3 score over the seven LLMs. From Figure~\ref{fig:difficulty}, a strong predictor of score is the evaluation time of the trusted model, a proxy for how much physics the candidate must implement (Spearman $\rho = -0.56$ over the 66 problems). 10 of the 12 problems with a mean score of 50 or more evaluate in under 1\,ms. The mean score on the 27 problems under 1\,ms is 42, while it is only 14 on the 17 problems whose trusted primal model runs for more than 100\,ms. In contrast, scores show a weak negative correlation with the number of design variables and almost no correlation with the number of constraints ($\rho = -0.23$ and $0.03$, respectively). For instance, a 96-variable, 132-constraint rocket-landing trajectory problem whose primal model evaluates in 0.16\,ms is solved in the sweep. We also discover that scores fall with the length of the model description, from 54 on the 5 problems whose T1 prompt is under 8{,}000 characters to 25 on the 30 problems above 16{,}000. All eight problems that no LLM solved in the single-shot experiments take more than 10\,ms to evaluate, and 7 of them are wing models built on aerostructural, shell finite-element or vortex-lattice analyses. Scores also differ depending on the field: electrical machines, whose models evaluate fastest (median 0.4\,ms), score 43, second only to the canonical MDO problems (49), while aircraft (26, median 20\,ms) accounts for 7 of the 8 problems no LLM solves. However, we attribute these differences in scores between fields to the higher complexity and implementation difficulty of the aerospace problems in this suite. The scores cannot be explained directly by memorization. The 45 problems adapted from published packages and the 18 novel formulations score alike (30.0 against 28.4). 

\subsection{Coding agent performance}
\label{sec:agentlane}
\begin{figure}[ht]
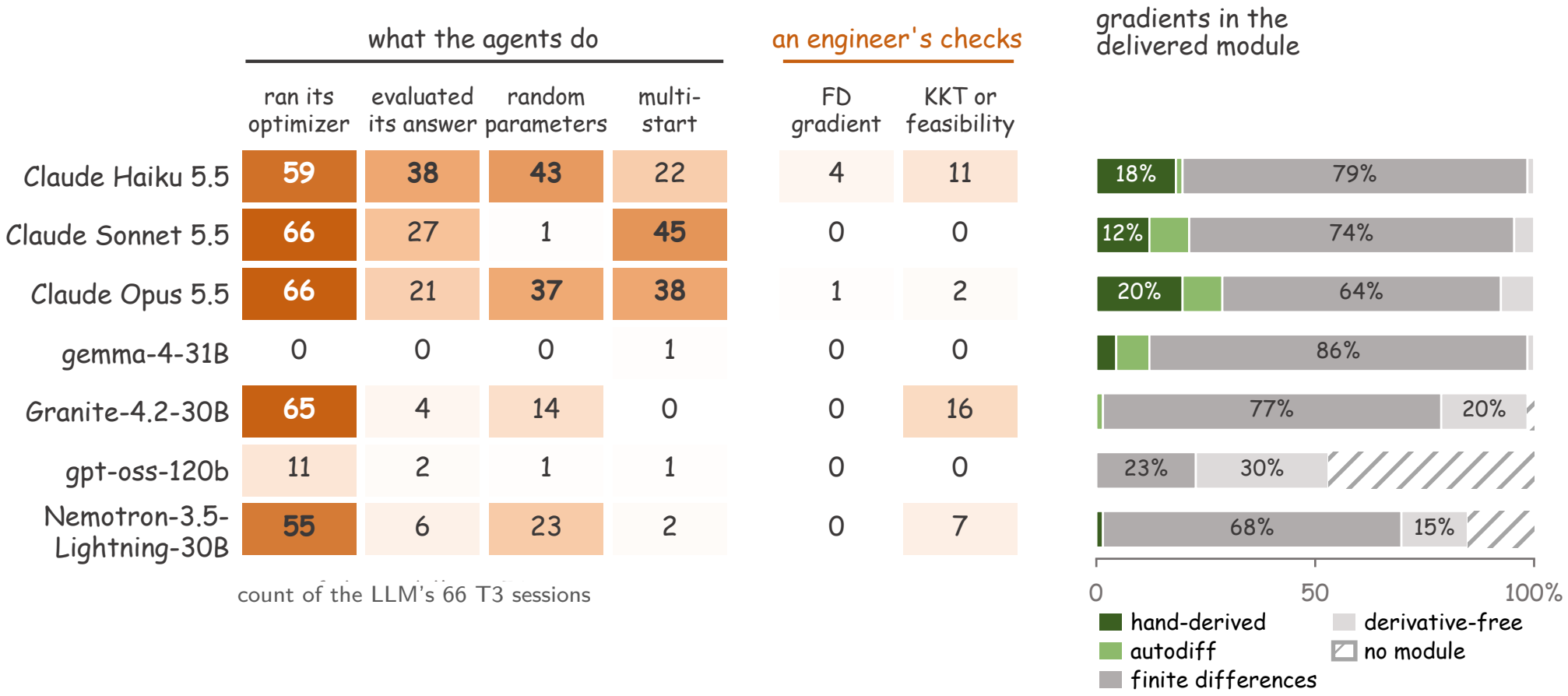

\centering
\MDOBenchAgentPlot
\caption{What the coding agents do on T3, over each LLM's 66 sessions. Left: the number of sessions in which the agent ran its own optimizer, evaluated its primal model at the returned design, reran the optimizer at parameters drawn at random from the ranges the prompt discloses, or delivered a multi-start optimizer, and the number in which it ran either of the two reference-free checks: derivatives against finite differences (FD), and the returned design against feasibility or the KKT conditions. Right: where the delivered \texttt{optimize()} gets its gradients.}
\label{fig:agent}
\end{figure}
In its agentic harness, Claude Opus~5.5 improves the most, passing T3 on 55 of the 66 problems, compared with a mean of 43.3 in the single-shot setting, and its score rises from 50.0 to 64.7, the highest of the sweep (Table~\ref{tab:leaderboard}). The other Claude LLMs do not see such improvement---Haiku~5.5 goes from 53.4 to 52.0 and Sonnet~5.5 improves from 50.6 to 52.0. Among the open-weight LLMs, gemma-4-31B (20.4 to 19.5) and Granite-4.2-30B (19.2 to 19.1) stay level. Nemotron-3.5-Lightning-30B gains (4.7 to 11.1), and gpt-oss-120b falls (13.9 to 6.3). On T1 and T2, moving from the single-shot setting to the coding-agent setting raises every Claude LLM's score by 0.8 to 7.8 points and lowers every open-weight LLM's score (Appendix~\ref{app:t1t2}).

The Claude agents check their work by running the optimizer (Figure~\ref{fig:agent}, left). They run their own optimizer in 59 to 66 of their 66 T3 sessions and evaluate their primal model at the returned design in 21 to 38. Claude Haiku~5.5 and Opus~5.5 additionally choose to rerun the optimizer at parameters drawn at random from the ranges the prompt discloses (43 and 37 sessions), which mirrors how the harness grades. Claude Sonnet~5.5 and Opus~5.5 also build a multi-start loop into the module (45 and 38). Sessions that do so pass more often: Claude Haiku~5.5 passes 35 of the 43 tasks where it uses a random-parameter test and 10 of the remaining 23 where it does not. For Claude Sonnet~5.5, 36 of 45 problems where it uses a multistart optimizer pass while only 9 out of the remaining 21 problems pass. 

\subsection{Runtime performance profiles}
\label{res:dolan-more}
\begin{figure}[ht]
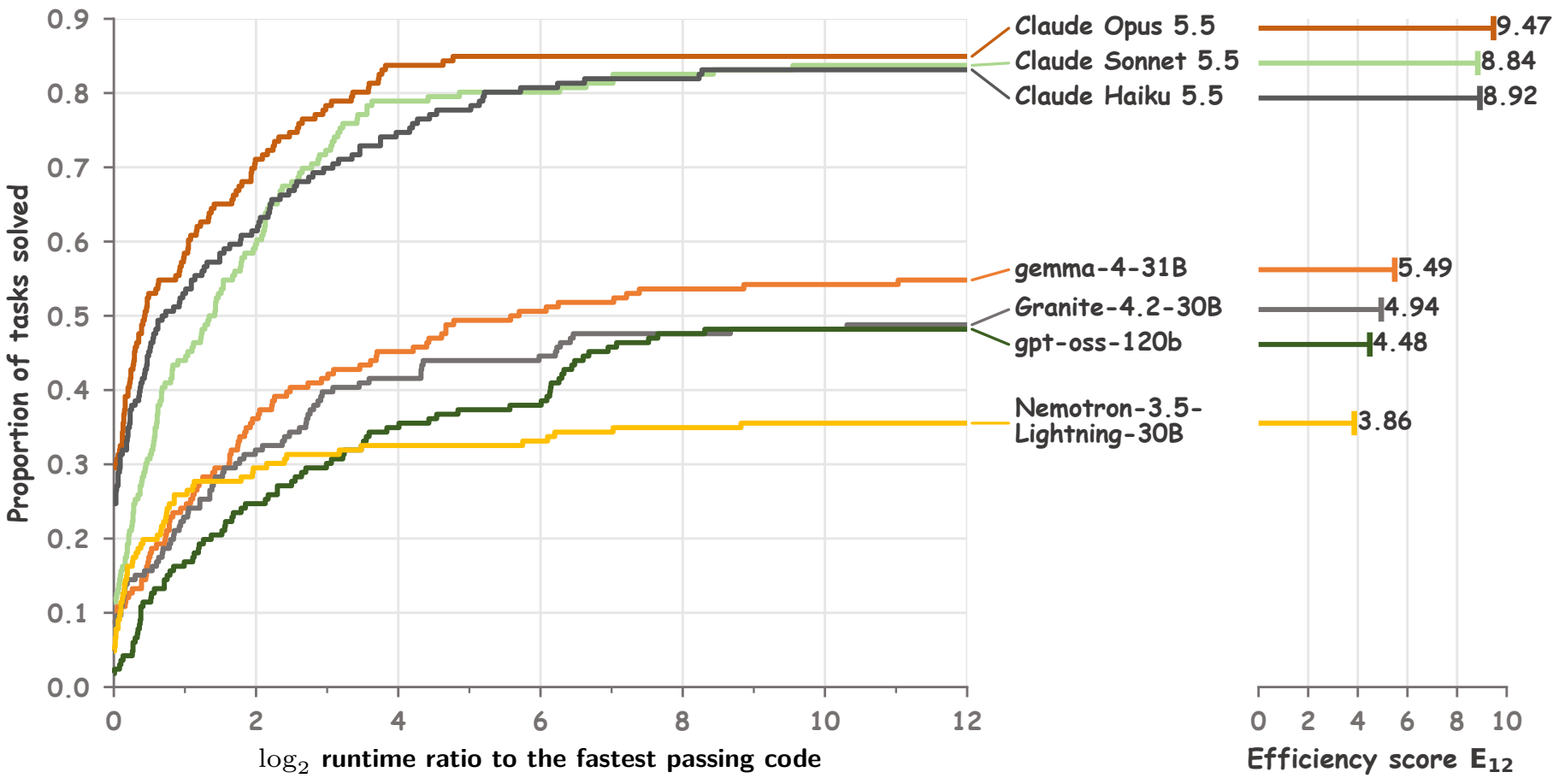

\centering
\MDOBenchEfficiencyPlot
\caption{Runtime efficiency of correct single-shot implementations across all three tasks (T1, T2, and T3) per LLM. Left: Dolan--Mor\'e performance profile over the 166 tasks; a curve at $x$ is the share of tasks the candidate passes within $2^x$ times the runtime of the fastest correct submission on those tasks. Right: the efficiency score $E_{12}$, the area under each curve.}
\label{fig:efficiency}
\end{figure}

Figure~\ref{fig:efficiency} shows a Dolan--Mor\'e performance profile and plots an efficiency score for each LLM. The $x$-axis is each correct submission's runtime relative to the fastest correct submission of the same task among the seven LLMs, on a $\log_2$ scale. If every correct submission of an LLM were the fastest, its $E_{12}$ would be 12 times its share of tasks solved.

Compared to the leaderboard score, the efficiency score offers a more direct comparison of runtime efficiency across LLMs. The three Claude LLMs solve 138 to 141 of the 166 tasks. Claude Opus~5.5 writes the fastest submission on 49 of the 166 tasks among all 7 LLMs, Claude Haiku~5.5 on 41 and Claude Sonnet~5.5 on 18, and half of Opus's correct submissions run within 1.2 times the fastest, against 1.8 times for Sonnet. Opus therefore leads the profile and stands out as the highest-scoring LLM on the efficiency metric even though Haiku still leads according to the single-shot T3 score.

The margin between the fastest and other correct submissions is considerable. Of the 729 correct submissions, 584 are not the fastest on their task, and these run on average 3.7 times as long as the fastest correct submission of the same task (geometric mean, the average on the $\log_2$ axis of the figure), ranging from about 2.5 times for Claude Opus~5.5 and Nemotron-3.5-Lightning-30B to 7.0 times for gpt-oss-120b. In MDO, where model evaluations are often expensive, a slowdown of this magnitude can substantially increase total optimization time. Current LLMs therefore have significant room to improve in generating fast MDO implementations.

\section{Limitations}
\label{sec:limitation}
The problem suite is not a fully accurate reflection of all engineering domains, and the most complex problems are ported from open-source aerospace engineering libraries. The T3 optimality check verifies the first-order necessary conditions of local optimality and cannot distinguish between saddle points and local minimizers. Furthermore, all optimization problems in this suite are continuous, and discrete optimization problems are not within scope. Whether full speed credit for T3 is achievable for all problems remains unclear.

\section{Conclusion}
\label{sec:conclusion}
We presented MDOBench, a coding benchmark for multidisciplinary design optimization. In the single-shot setting, Claude Haiku 5.5 is the best-performing LLM on the optimization tasks (T3), with a score of 53.4 out of 100. In the coding-agent setting, Claude Opus 5.5 is the best-performing LLM on the optimization tasks (T3), with a score of 64.7 out of 100. Claude Opus 5.5 passed T3 on 55 of the 66 problems in the coding-agent setting and earned the highest single-shot efficiency score across all three tasks.

Writing correct and efficient MDO code remains difficult for frontier LLMs and coding agents. The large runtime differences among correct implementations (geometric mean runtime ratios of 2.5 to 7.0 across LLMs, comparing slower correct submissions with the fastest correct submission for each task) show the value of measuring efficiency alongside correctness. An optimized engineering result has always required rigorous verification to be trusted \citep{oberkampfroy2010,nasastd7009a}. For practitioners, the grading harness can help verify code produced by coding agents \citep{frontiereng}.

The long-term goal of this work is to accelerate MDO research with AI. Future work includes testing additional frontier algorithms, developing efficient reference implementations, and expanding the problem suite to cover a wider range of engineering domains and model classes. The grading harness could also supply the signals for training coding agents \citep{pan2024swegym} through reinforcement learning with verifiable rewards (RLVR) \citep{lambert2024tulu3,deepseekai2025r1,rlvrsu}.
\bibliographystyle{tmlr}
\bibliography{references}

\begin{thebibliography}{177}
\providecommand{\natexlab}[1]{#1}
\providecommand{\url}[1]{\texttt{#1}}
\expandafter\ifx\csname urlstyle\endcsname\relax
  \providecommand{\doi}[1]{doi: #1}\else
  \providecommand{\doi}{doi: \begingroup \urlstyle{rm}\Url}\fi

\bibitem[AhmadiTeshnizi et~al.(2024)AhmadiTeshnizi, Gao, and Udell]{optimus}
Ali AhmadiTeshnizi, Wenzhi Gao, and Madeleine Udell.
\newblock {OptiMUS}: Scalable optimization modeling with {(MI)LP} solvers and large language models.
\newblock In \emph{Proceedings of the 41st International Conference on Machine Learning (ICML)}, volume 235 of \emph{Proceedings of Machine Learning Research}, pp.\  577--596, 2024.
\newblock URL \url{https://proceedings.mlr.press/v235/ahmaditeshnizi24a.html}.

\bibitem[Allison \& Herber(2014)Allison and Herber]{allisonherber2014dynamic}
James~T. Allison and Daniel~R. Herber.
\newblock {Multidisciplinary Design Optimization of Dynamic Engineering Systems}.
\newblock \emph{AIAA Journal}, 52\penalty0 (4):\penalty0 691--710, 2014.
\newblock \doi{10.2514/1.J052182}.

\bibitem[Anderson(1999)]{anderson1999performance}
John~D. Anderson.
\newblock \emph{Aircraft Performance and Design}.
\newblock WCB/McGraw-Hill, 1999.
\newblock ISBN 9780070019713.

\bibitem[Anderson \& Fouad(1977)Anderson and Fouad]{andersonfouad1977}
Paul~M. Anderson and A.~A. Fouad.
\newblock \emph{Power System Control and Stability}.
\newblock Iowa State University Press, 1977.
\newblock ISBN 9780813812458.

\bibitem[Andreassen et~al.(2011)Andreassen, Clausen, Schevenels, Lazarov, and Sigmund]{andreassen2011top88}
Erik Andreassen, Anders Clausen, Mattias Schevenels, Boyan~S. Lazarov, and Ole Sigmund.
\newblock Efficient topology optimization in {MATLAB} using 88 lines of code.
\newblock \emph{Structural and Multidisciplinary Optimization}, 43\penalty0 (1):\penalty0 1--16, 2011.
\newblock \doi{10.1007/s00158-010-0594-7}.

\bibitem[{Anthropic}(2025)]{claudecode}
{Anthropic}.
\newblock {Claude Code}.
\newblock Computer software, 2025.
\newblock URL \url{https://github.com/anthropics/claude-code}.
\newblock User version 2.1.316.

\bibitem[Balesdent et~al.(2012)Balesdent, B{\'e}rend, D{\'e}pinc{\'e}, and Chriette]{balesdent2012launch}
Mathieu Balesdent, Nicolas B{\'e}rend, Philippe D{\'e}pinc{\'e}, and Abdelhamid Chriette.
\newblock {A Survey of Multidisciplinary Design Optimization Methods in Launch Vehicle Design}.
\newblock \emph{Structural and Multidisciplinary Optimization}, 45\penalty0 (5):\penalty0 619--642, 2012.
\newblock \doi{10.1007/s00158-011-0701-4}.

\bibitem[Bandhauer et~al.(2011)Bandhauer, Garimella, and Fuller]{bandhauer2011}
Todd~M. Bandhauer, Srinivas Garimella, and Thomas~F. Fuller.
\newblock A critical review of thermal issues in lithium-ion batteries.
\newblock \emph{Journal of The Electrochemical Society}, 158\penalty0 (3):\penalty0 R1--R25, 2011.
\newblock \doi{10.1149/1.3515880}.

\bibitem[Barbir(2005)]{barbir2005}
Frano Barbir.
\newblock \emph{{PEM} Fuel Cells: Theory and Practice}.
\newblock Elsevier Academic Press, 2005.
\newblock ISBN 9780120781423.

\bibitem[Bartz(1957)]{bartz1957}
D.~R. Bartz.
\newblock A simple equation for rapid estimation of rocket nozzle convective heat transfer coefficients.
\newblock \emph{Jet Propulsion}, 27\penalty0 (1):\penalty0 49--51, 1957.
\newblock \doi{10.2514/8.12572}.

\bibitem[Bastankhah \& Port{\'e}-Agel(2016)Bastankhah and Port{\'e}-Agel]{bastankhah2016}
Majid Bastankhah and Fernando Port{\'e}-Agel.
\newblock Experimental and theoretical study of wind turbine wakes in yawed conditions.
\newblock \emph{Journal of Fluid Mechanics}, 806:\penalty0 506--541, 2016.
\newblock \doi{10.1017/jfm.2016.595}.

\bibitem[Bends{\o}e(1989)]{bendsoe1989}
Martin~P. Bends{\o}e.
\newblock Optimal shape design as a material distribution problem.
\newblock \emph{Structural Optimization}, 1\penalty0 (4):\penalty0 193--202, 1989.
\newblock \doi{10.1007/BF01650949}.

\bibitem[Bends{\o}e \& Sigmund(2003)Bends{\o}e and Sigmund]{bendsoesigmund2003}
Martin~P. Bends{\o}e and Ole Sigmund.
\newblock \emph{Topology Optimization: Theory, Methods, and Applications}.
\newblock Springer, 2 edition, 2003.
\newblock ISBN 9783540429920.

\bibitem[Bergman et~al.(2011)Bergman, Lavine, Incropera, and DeWitt]{incropera2011}
Theodore~L. Bergman, Adrienne~S. Lavine, Frank~P. Incropera, and David~P. DeWitt.
\newblock \emph{Fundamentals of Heat and Mass Transfer}.
\newblock John Wiley and Sons, 7 edition, 2011.

\bibitem[Betts(2010)]{betts2010}
John~T. Betts.
\newblock \emph{Practical Methods for Optimal Control and Estimation Using Nonlinear Programming}.
\newblock Society for Industrial and Applied Mathematics, 2 edition, 2010.
\newblock ISBN 9780898716887.
\newblock \doi{10.1137/1.9780898718577}.

\bibitem[Bhagwat \& Leishman(2002)Bhagwat and Leishman]{bhagwatleishman2002}
Mahendra~J. Bhagwat and J.~Gordon Leishman.
\newblock Generalized viscous vortex model for application to free-vortex wake and aeroacoustic calculations.
\newblock In \emph{Proceedings of the 58th Annual Forum of the American Helicopter Society}, pp.\  1--16, 2002.
\newblock \doi{10.4050/VFS-F58-00078}.

\bibitem[Bisplinghoff et~al.(1955)Bisplinghoff, Ashley, and Halfman]{bisplinghoff1955}
Raymond~L. Bisplinghoff, Holt Ashley, and Robert~L. Halfman.
\newblock \emph{Aeroelasticity}.
\newblock Addison-Wesley, 1955.

\bibitem[Boley \& Weiner(1960)Boley and Weiner]{boleyweiner1960}
Bruno~A. Boley and Jerome~H. Weiner.
\newblock \emph{Theory of Thermal Stresses}.
\newblock John Wiley and Sons, 1960.

\bibitem[Bottasso et~al.(2012)Bottasso, Campagnolo, and Croce]{bottasso2012}
C.~L. Bottasso, F.~Campagnolo, and A.~Croce.
\newblock Multi-disciplinary constrained optimization of wind turbines.
\newblock \emph{Multibody System Dynamics}, 27\penalty0 (1):\penalty0 21--53, 2012.
\newblock \doi{10.1007/s11044-011-9271-x}.

\bibitem[Brelje \& Martins(2018)Brelje and Martins]{brelje2018openconcept}
Benjamin~J. Brelje and Joaquim R. R.~A. Martins.
\newblock Development of a conceptual design model for aircraft electric propulsion with efficient gradients.
\newblock In \emph{2018 AIAA/IEEE Electric Aircraft Technologies Symposium}, 2018.
\newblock \doi{10.2514/6.2018-4979}.

\bibitem[Burton et~al.(2011)Burton, Jenkins, Sharpe, and Bossanyi]{burton2011windhandbook}
Tony Burton, Nick Jenkins, David Sharpe, and Ervin Bossanyi.
\newblock \emph{Wind Energy Handbook}.
\newblock John Wiley and Sons, 2 edition, 2011.

\bibitem[Carpentier(1962)]{carpentier1962}
Jean Carpentier.
\newblock Contribution {\`a} l'{\'e}tude du dispatching {\'e}conomique.
\newblock \emph{Bulletin de la Soci{\'e}t{\'e} Fran{\c c}aise des {\'E}lectriciens, 8e s{\'e}rie}, 3\penalty0 (32):\penalty0 431--447, 1962.

\bibitem[{Center for AI Safety} et~al.(2026){Center for AI Safety}, {Scale AI}, and {HLE Contributors Consortium}]{cais2026hle}
{Center for AI Safety}, {Scale AI}, and {HLE Contributors Consortium}.
\newblock A benchmark of expert-level academic questions to assess {AI} capabilities.
\newblock \emph{Nature}, 649\penalty0 (8099):\penalty0 1139--1146, 2026.
\newblock \doi{10.1038/s41586-025-09962-4}.
\newblock Introduces Humanity's Last Exam (HLE); arXiv:2501.14249.

\bibitem[Chen et~al.(2026)Chen, Wang, Cai, Hu, Li, Huang, Deng, Liang, Kong, Ren, Samaranayake, Gomes, and Zhang]{heurigym}
Hongzheng Chen, Yingheng Wang, Yaohui Cai, Hins Hu, Jiajie Li, Shirley Huang, Chenhui Deng, Rongjian Liang, Shufeng Kong, Haoxing Ren, Samitha Samaranayake, Carla~P. Gomes, and Zhiru Zhang.
\newblock {HeuriGym: An Agentic Benchmark for LLM-Crafted Heuristics in Combinatorial Optimization}.
\newblock In \emph{International Conference on Learning Representations (ICLR)}, 2026.
\newblock URL \url{https://arxiv.org/abs/2506.07972}.

\bibitem[Chi et~al.(2026)Chi, Hong, Jiang, Luo, Yang, Zhang, Cao, Fan, He, Hao, Jin, Lei, Liu, Qian, Wang, Wang, Zheng, Zhou, Xiao, Cai, and Na]{frontiereng}
Yizhe Chi, Deyao Hong, Dapeng Jiang, Tianwei Luo, Kaisen Yang, Boshi Zhang, Zhe Cao, Xiaoyan Fan, Bingxiang He, Han Hao, Weiyang Jin, Dianqiao Lei, Qingle Liu, Houde Qian, Bowen Wang, Situ Wang, Youjie Zheng, Yifan Zhou, Calvin Xiao, Eren Cai, and Qinhuai Na.
\newblock {Frontier-Eng: Benchmarking Self-Evolving Agents on Real-World Engineering Tasks with Generative Optimization}, 2026.
\newblock arXiv preprint arXiv:2604.12290.

\bibitem[Cook et~al.(2002)Cook, Malkus, Plesha, and Witt]{cook2002fea}
Robert~D. Cook, David~S. Malkus, Michael~E. Plesha, and Robert~J. Witt.
\newblock \emph{Concepts and Applications of Finite Element Analysis}.
\newblock John Wiley and Sons, 4 edition, 2002.
\newblock ISBN 9780471356059.

\bibitem[de~Boor(2001)]{deboor2001splines}
Carl de~Boor.
\newblock \emph{A Practical Guide to Splines}.
\newblock Springer, revised edition, 2001.
\newblock ISBN 9780387953663.

\bibitem[{DeepSeek-AI}(2025)]{deepseekai2025r1}
{DeepSeek-AI}.
\newblock {DeepSeek-R1} incentivizes reasoning in {LLMs} through reinforcement learning.
\newblock \emph{Nature}, 645\penalty0 (8081):\penalty0 633--638, 2025.
\newblock \doi{10.1038/s41586-025-09422-z}.
\newblock arXiv:2501.12948.

\bibitem[Digumarti et~al.(2014)Digumarti, Gehring, Coros, Hwangbo, and Siegwart]{digumarti2014}
Krishna~Manaswi Digumarti, Christian Gehring, Stelian Coros, Jemin Hwangbo, and Roland Siegwart.
\newblock Concurrent optimization of mechanical design and locomotion control of a legged robot.
\newblock In \emph{Mobile Service Robotics: Proceedings of the 17th International Conference on Climbing and Walking Robots (CLAWAR)}, pp.\  315--323. World Scientific, 2014.
\newblock \doi{10.1142/9789814623353_0037}.

\bibitem[Dittus \& Boelter(1930)Dittus and Boelter]{dittusboelter1930}
F.~W. Dittus and L.~M.~K. Boelter.
\newblock Heat transfer in automobile radiators of the tubular type.
\newblock \emph{University of California Publications in Engineering}, 2\penalty0 (13):\penalty0 443--461, 1930.
\newblock Reprinted in International Communications in Heat and Mass Transfer 12(1):3--22, 1985, doi:10.1016/0735-1933(85)90003-X.

\bibitem[Dolan \& Mor{\'e}(2002)Dolan and Mor{\'e}]{dolanmore2002}
Elizabeth~D. Dolan and Jorge~J. Mor{\'e}.
\newblock Benchmarking optimization software with performance profiles.
\newblock \emph{Mathematical Programming}, 91\penalty0 (2):\penalty0 201--213, 2002.
\newblock \doi{10.1007/s101070100263}.

\bibitem[Douglas(1988)]{douglas1988}
James~M. Douglas.
\newblock \emph{Conceptual Design of Chemical Processes}.
\newblock McGraw-Hill, 1988.
\newblock ISBN 9780070177628.

\bibitem[Dykes et~al.(2024)Dykes, Ning, Scott, Graf, Barter, Bortolotti, Key, Abbas, Gaetner, Quick, Frontin, Zalkind, Parsons, King, and Quon]{dykes2024wisdem}
Katherine Dykes, S.~Andrew Ning, George Scott, Peter Graf, Garrett Barter, Pietro Bortolotti, Alicia Key, Nikhar Abbas, Evan Gaetner, Julian Quick, Cory Frontin, Daniel Zalkind, Taylor Parsons, Ryan King, and Eliot Quon.
\newblock {WISDEM}{\textregistered} v3.15.2 (wind-plant integrated system design and engineering model) [{SWR}-14-05].
\newblock Computer software, National Renewable Energy Laboratory, 2024.
\newblock URL \url{https://github.com/WISDEM/WISDEM}.

\bibitem[{European Committee for Standardization}(2007)]{en199316}
{European Committee for Standardization}.
\newblock \emph{{Eurocode 3}: Design of Steel Structures --- Part 1-6: Strength and Stability of Shell Structures}.
\newblock European Committee for Standardization (CEN), Brussels, 2007.
\newblock EN 1993-1-6:2007.

\bibitem[Falck et~al.(2021)Falck, Gray, Ponnapalli, and Wright]{falck2021dymos}
Robert Falck, Justin~S. Gray, Kaushik Ponnapalli, and Ted Wright.
\newblock dymos: A {Python} package for optimal control of multidisciplinary systems.
\newblock \emph{Journal of Open Source Software}, 6\penalty0 (59):\penalty0 2809, 2021.
\newblock \doi{10.21105/joss.02809}.

\bibitem[Fazliani et~al.(2026)Fazliani, Chawla, Guo, Shen, Ihme, and Udell]{shapebench}
Shaghayegh Fazliani, Krissh Chawla, Jack Guo, Yiren Shen, Matthias Ihme, and Madeleine Udell.
\newblock {ShapeBench: A Scalable Benchmark and Diagnostic Suite for Standardized Evaluation in Aerodynamic Shape Optimization}, 2026.
\newblock arXiv preprint arXiv:2605.20763.

\bibitem[Felten et~al.(2025)Felten, Apaza, Br{\"a}unlich, Diniz, Dong, Drake, Habibi, Hoffman, Keeler, Massoudi, VanGessel, and Fuge]{engibench}
Florian Felten, Gabriel Apaza, Gerhard Br{\"a}unlich, Cashen Diniz, Xuliang Dong, Arthur Drake, Milad Habibi, Nathaniel~J. Hoffman, Matthew Keeler, Soheyl Massoudi, Francis~G. VanGessel, and Mark Fuge.
\newblock {EngiBench}: A framework for data-driven engineering design research.
\newblock In \emph{Advances in Neural Information Processing Systems (NeurIPS), Datasets and Benchmarks Track}, volume~38, 2025.
\newblock URL \url{https://arxiv.org/abs/2508.00831}.

\bibitem[Flager et~al.(2009)Flager, Welle, Bansal, Soremekun, and Haymaker]{flager2009building}
Forest Flager, Benjamin Welle, Prasun Bansal, Grant Soremekun, and John Haymaker.
\newblock {Multidisciplinary Process Integration and Design Optimization of a Classroom Building}.
\newblock \emph{Journal of Information Technology in Construction (ITcon)}, 14:\penalty0 595--612, 2009.
\newblock URL \url{https://www.itcon.org/2009/38}.

\bibitem[Fritsch \& Butland(1984)Fritsch and Butland]{fritschbutland1984}
F.~N. Fritsch and J.~Butland.
\newblock A method for constructing local monotone piecewise cubic interpolants.
\newblock \emph{SIAM Journal on Scientific and Statistical Computing}, 5\penalty0 (2):\penalty0 300--304, 1984.
\newblock \doi{10.1137/0905021}.

\bibitem[Fritsch \& Carlson(1980)Fritsch and Carlson]{fritschcarlson1980}
F.~N. Fritsch and R.~E. Carlson.
\newblock Monotone piecewise cubic interpolation.
\newblock \emph{SIAM Journal on Numerical Analysis}, 17\penalty0 (2):\penalty0 238--246, 1980.
\newblock \doi{10.1137/0717021}.

\bibitem[Fu et~al.(2026)Fu, Huang, Dai, Feng, Zhang, and Zhu]{optiagentbench}
Yongchang Fu, Xinjie Huang, Chengjun Dai, Chengzhe Feng, Junshao Zhang, and Hong Zhu.
\newblock {Opti-Agent-Bench: Benchmarking End-to-End Optimization R\&D Agents on Real-World Business Problems}, 2026.
\newblock arXiv preprint arXiv:2607.10768.

\bibitem[Gallard et~al.(2018)Gallard, Vanaret, Gu{\'e}not, Gachelin, Lafage, Pauwels, Barjhoux, and Gazaix]{gemseo}
Fran{\c c}ois Gallard, Charlie Vanaret, Damien Gu{\'e}not, Vincent Gachelin, R{\'e}mi Lafage, Benoit Pauwels, Pierre-Jean Barjhoux, and Anne Gazaix.
\newblock {GEMS}: A {Python} library for automation of multidisciplinary design optimization process generation.
\newblock In \emph{2018 AIAA/ASCE/AHS/ASC Structures, Structural Dynamics, and Materials Conference}, 2018.
\newblock \doi{10.2514/6.2018-0657}.
\newblock AIAA 2018-0657.

\bibitem[Gandarillas et~al.(2024)Gandarillas, Joshy, Sperry, Ivanov, and Hwang]{gandarillas2024csdl}
Victor Gandarillas, Anugrah~Jo Joshy, Mark~Z. Sperry, Alexander~K. Ivanov, and John~T. Hwang.
\newblock A graph-based methodology for constructing computational models that automates adjoint-based sensitivity analysis.
\newblock \emph{Structural and Multidisciplinary Optimization}, 67\penalty0 (5):\penalty0 76, 2024.
\newblock \doi{10.1007/s00158-024-03792-0}.

\bibitem[Gilmore(2002)]{gilmore2002}
David~G. Gilmore (ed.).
\newblock \emph{Spacecraft Thermal Control Handbook, Volume I: Fundamental Technologies}.
\newblock The Aerospace Press / AIAA, 2 edition, 2002.
\newblock ISBN 9781884989117.

\bibitem[Gnielinski(1976)]{gnielinski1976}
Volker Gnielinski.
\newblock New equations for heat and mass transfer in turbulent pipe and channel flow.
\newblock \emph{International Chemical Engineering}, 16\penalty0 (2):\penalty0 359--368, 1976.

\bibitem[Goldsmid(2010)]{goldsmid2010}
H.~Julian Goldsmid.
\newblock \emph{Introduction to Thermoelectricity}.
\newblock Springer, 2010.
\newblock ISBN 9783642007156.

\bibitem[Gordon \& McBride(1994)Gordon and McBride]{gordonmcbride1994}
Sanford Gordon and Bonnie~J. McBride.
\newblock Computer program for calculation of complex chemical equilibrium compositions and applications. part i: Analysis.
\newblock Technical Report NASA RP-1311, NASA Lewis Research Center, 1994.
\newblock URL \url{https://ntrs.nasa.gov/citations/19950013764}.

\bibitem[Gottweis et~al.(2026)Gottweis, Weng, Daryin, Tu, Sirkovic, et~al.]{gottweis2025coscientist}
Juraj Gottweis, Wei-Hung Weng, Alexander Daryin, Tao Tu, Petar Sirkovic, et~al.
\newblock Accelerating scientific discovery with {Co-Scientist}.
\newblock \emph{Nature}, 655\penalty0 (8122):\penalty0 487--496, 2026.
\newblock \doi{10.1038/s41586-026-10644-y}.
\newblock arXiv:2502.18864.

\bibitem[Gray \& Martins(2024)Gray and Martins]{graymartins2024stw}
Alasdair~C. Gray and Joaquim R. R.~A. Martins.
\newblock A proposed benchmark model for practical aeroelastic optimization of aircraft wings.
\newblock In \emph{AIAA SCITECH 2024 Forum}, 2024.
\newblock \doi{10.2514/6.2024-2775}.
\newblock AIAA Paper 2024-2775.

\bibitem[Gray et~al.(2019)Gray, Hwang, Martins, Moore, and Naylor]{openmdao}
Justin~S. Gray, John~T. Hwang, Joaquim R. R.~A. Martins, Kenneth~T. Moore, and Bret~A. Naylor.
\newblock {OpenMDAO}: An open-source framework for multidisciplinary design, analysis, and optimization.
\newblock \emph{Structural and Multidisciplinary Optimization}, 59\penalty0 (4):\penalty0 1075--1104, 2019.
\newblock \doi{10.1007/s00158-019-02211-z}.
\newblock URL \url{https://doi.org/10.1007/s00158-019-02211-z}.

\bibitem[Gummel(1964)]{gummel1964}
H.~K. Gummel.
\newblock A self-consistent iterative scheme for one-dimensional steady state transistor calculations.
\newblock \emph{IEEE Transactions on Electron Devices}, 11\penalty0 (10):\penalty0 455--465, 1964.
\newblock \doi{10.1109/T-ED.1964.15364}.

\bibitem[Guo et~al.(2025{\natexlab{a}})Guo, Li, Liu, Luo, Yu, Dong, Zhang, and Zhang]{mdoagent}
Bingkun Guo, Wentian Li, Xiaojian Liu, Jiaqi Luo, Zibin Yu, Dalong Dong, Shuyou Zhang, and Yiming Zhang.
\newblock {A Multidisciplinary Design and Optimization (MDO) Agent Driven by Large Language Models}, 2025{\natexlab{a}}.
\newblock arXiv preprint arXiv:2511.17511.

\bibitem[Guo et~al.(2025{\natexlab{b}})Guo, Park, Qian, Hughes, and Liu]{llmcae}
Jiachen Guo, Chanwook Park, Dong Qian, Thomas J.~R. Hughes, and Wing~Kam Liu.
\newblock {Large language model-empowered next-generation computer-aided engineering}, 2025{\natexlab{b}}.
\newblock arXiv preprint arXiv:2509.11447.

\bibitem[Ha et~al.(2018)Ha, Coros, Alspach, Kim, and Yamane]{ha2018codesign}
Sehoon Ha, Stelian Coros, Alexander Alspach, Joohyung Kim, and Katsu Yamane.
\newblock Computational co-optimization of design parameters and motion trajectories for robotic systems.
\newblock \emph{The International Journal of Robotics Research}, 37\penalty0 (13--14):\penalty0 1521--1536, 2018.
\newblock \doi{10.1177/0278364918771172}.

\bibitem[Haghighat et~al.(2012)Haghighat, Martins, and Liu]{haghighat2012aeroservoelastic}
Sohrab Haghighat, Joaquim R. R.~A. Martins, and Hugh H.~T. Liu.
\newblock Aeroservoelastic design optimization of a flexible wing.
\newblock \emph{Journal of Aircraft}, 49\penalty0 (2):\penalty0 432--443, 2012.
\newblock \doi{10.2514/1.C031344}.

\bibitem[Hansen(2008)]{hansen2008windturbines}
Martin O.~L. Hansen.
\newblock \emph{Aerodynamics of Wind Turbines}.
\newblock Earthscan, 2 edition, 2008.
\newblock ISBN 9781844074389.

\bibitem[Hendricks \& Gray(2019)Hendricks and Gray]{hendricks2019pycycle}
Eric~S. Hendricks and Justin~S. Gray.
\newblock {pyCycle}: A tool for efficient optimization of gas turbine engine cycles.
\newblock \emph{Aerospace}, 6\penalty0 (8):\penalty0 87, 2019.
\newblock \doi{10.3390/aerospace6080087}.

\bibitem[Hendrycks et~al.(2021)Hendrycks, Burns, Basart, Zou, Mazeika, Song, and Steinhardt]{hendrycks2021mmlu}
Dan Hendrycks, Collin Burns, Steven Basart, Andy Zou, Mantas Mazeika, Dawn Song, and Jacob Steinhardt.
\newblock Measuring massive multitask language understanding.
\newblock In \emph{International Conference on Learning Representations (ICLR)}, 2021.
\newblock URL \url{https://openreview.net/forum?id=d7KBjmI3GmQ}.

\bibitem[Hoburg \& Abbeel(2014)Hoburg and Abbeel]{hoburgabbeel2014}
Warren Hoburg and Pieter Abbeel.
\newblock Geometric programming for aircraft design optimization.
\newblock \emph{AIAA Journal}, 52\penalty0 (11):\penalty0 2414--2426, 2014.
\newblock \doi{10.2514/1.J052732}.

\bibitem[Hodges \& Pierce(2011)Hodges and Pierce]{hodgespierce2011}
Dewey~H. Hodges and G.~Alvin Pierce.
\newblock \emph{Introduction to Structural Dynamics and Aeroelasticity}.
\newblock Cambridge University Press, 2 edition, 2011.
\newblock ISBN 9780521195904.

\bibitem[Hower \& Govil(1974)Hower and Govil]{howergovil1974}
P.~L. Hower and P.~K. Govil.
\newblock Comparison of one- and two-dimensional models of transistor thermal instability.
\newblock \emph{IEEE Transactions on Electron Devices}, 21\penalty0 (10):\penalty0 617--623, 1974.
\newblock \doi{10.1109/T-ED.1974.17979}.

\bibitem[Husain(2003)]{husain2003}
Iqbal Husain.
\newblock \emph{Electric and Hybrid Vehicles: Design Fundamentals}.
\newblock CRC Press, 2003.
\newblock ISBN 9780849314667.

\bibitem[Huzel \& Huang(1992)Huzel and Huang]{huzelhuang1992}
Dieter~K. Huzel and David~H. Huang.
\newblock \emph{Modern Engineering for Design of Liquid-Propellant Rocket Engines}, volume 147 of \emph{Progress in Astronautics and Aeronautics}.
\newblock American Institute of Aeronautics and Astronautics, 1992.
\newblock ISBN 9781563470134.

\bibitem[Hwang et~al.(2014)Hwang, Lee, Cutler, and Martins]{hwang2014cadre}
John~T. Hwang, Dae~Young Lee, James~W. Cutler, and Joaquim R. R.~A. Martins.
\newblock Large-scale multidisciplinary optimization of a small satellite's design and operation.
\newblock \emph{Journal of Spacecraft and Rockets}, 51\penalty0 (5):\penalty0 1648--1663, 2014.
\newblock \doi{10.2514/1.A32751}.

\bibitem[Jain et~al.(2025)Jain, Han, Gu, Li, Yan, Zhang, Wang, Solar-Lezama, Sen, and Stoica]{jain2025livecodebench}
Naman Jain, King Han, Alex Gu, Wen-Ding Li, Fanjia Yan, Tianjun Zhang, Sida Wang, Armando Solar-Lezama, Koushik Sen, and Ion Stoica.
\newblock {LiveCodeBench}: Holistic and contamination free evaluation of large language models for code.
\newblock In \emph{International Conference on Learning Representations (ICLR)}, pp.\  58791--58831, 2025.
\newblock URL \url{https://openreview.net/forum?id=chfJJYC3iL}.

\bibitem[Jasa et~al.(2018)Jasa, Hwang, and Martins]{openaerostruct}
John~P. Jasa, John~T. Hwang, and Joaquim R. R.~A. Martins.
\newblock Open-source coupled aerostructural optimization using {Python}.
\newblock \emph{Structural and Multidisciplinary Optimization}, 57\penalty0 (4):\penalty0 1815--1827, 2018.
\newblock \doi{10.1007/s00158-018-1912-8}.
\newblock URL \url{https://doi.org/10.1007/s00158-018-1912-8}.

\bibitem[Jimenez et~al.(2024)Jimenez, Yang, Wettig, Yao, Pei, Press, and Narasimhan]{jimenez2024swebench}
Carlos~E. Jimenez, John Yang, Alexander Wettig, Shunyu Yao, Kexin Pei, Ofir Press, and Karthik Narasimhan.
\newblock {SWE}-bench: Can language models resolve real-world {G}ithub issues?
\newblock In \emph{International Conference on Learning Representations (ICLR)}, pp.\  54107--54157, 2024.
\newblock URL \url{https://openreview.net/forum?id=VTF8yNQM66}.

\bibitem[Jones(1999)]{jones1999composites}
Robert~M. Jones.
\newblock \emph{Mechanics of Composite Materials}.
\newblock Taylor and Francis, 2 edition, 1999.
\newblock ISBN 9781560327127.

\bibitem[Jonkman(2010)]{jonkman2010oc3}
J.~Jonkman.
\newblock Definition of the floating system for phase {IV} of {OC3}.
\newblock Technical Report NREL/TP-500-47535, National Renewable Energy Laboratory, 2010.

\bibitem[Jonkman et~al.(2009)Jonkman, Butterfield, Musial, and Scott]{jonkman2009nrel5mw}
J.~Jonkman, S.~Butterfield, W.~Musial, and G.~Scott.
\newblock Definition of a 5-{MW} reference wind turbine for offshore system development.
\newblock Technical Report NREL/TP-500-38060, National Renewable Energy Laboratory, 2009.

\bibitem[Joshy(2026)]{joshy2026modoptrepo}
Anugrah~Jo Joshy.
\newblock {modOpt}: A modular development environment and library for optimization algorithms.
\newblock Computer software, LGPL-3.0 license, 2026.
\newblock URL \url{https://github.com/LSDOlab/modopt}.
\newblock Version 0.3.1, commit 1b6b4db; Starship-landing examples \texttt{examples/ex\_16\_*starship\_landing\_*.py}.

\bibitem[Joshy \& Hwang(2026)Joshy and Hwang]{joshy2026modopt}
Anugrah~Jo Joshy and John~T. Hwang.
\newblock {modOpt}: A modular development environment and library for optimization algorithms.
\newblock \emph{Advances in Engineering Software}, 213:\penalty0 104084, 2026.
\newblock \doi{10.1016/j.advengsoft.2025.104084}.

\bibitem[Kassapoglou(2013)]{kassapoglou2013}
Christos Kassapoglou.
\newblock \emph{Design and Analysis of Composite Structures: With Applications to Aerospace Structures}.
\newblock John Wiley and Sons, 2 edition, 2013.
\newblock ISBN 9781118401606.
\newblock \doi{10.1002/9781118536933}.

\bibitem[Kati{\'c} et~al.(1986)Kati{\'c}, H{\o}jstrup, and Jensen]{katic1986}
I.~Kati{\'c}, J.~H{\o}jstrup, and N.~O. Jensen.
\newblock A simple model for cluster efficiency.
\newblock In \emph{Proceedings of the European Wind Energy Association Conference and Exhibition (EWEC '86), Rome}, volume~1, pp.\  407--410. A. Raguzzi, 1986.

\bibitem[Katz \& Plotkin(2001)Katz and Plotkin]{katzplotkin2001}
Joseph Katz and Allen Plotkin.
\newblock \emph{Low-Speed Aerodynamics}.
\newblock Cambridge University Press, 2 edition, 2001.
\newblock ISBN 9780521662192.
\newblock \doi{10.1017/CBO9780511810329}.

\bibitem[Kays \& London(1984)Kays and London]{kayslondon1984}
William~M. Kays and Alexander~L. London.
\newblock \emph{Compact Heat Exchangers}.
\newblock McGraw-Hill, 3 edition, 1984.
\newblock ISBN 9780070334182.

\bibitem[Kennedy \& Martins(2014)Kennedy and Martins]{kennedy2014tacs}
Graeme~J. Kennedy and Joaquim R. R.~A. Martins.
\newblock A parallel finite-element framework for large-scale gradient-based design optimization of high-performance structures.
\newblock \emph{Finite Elements in Analysis and Design}, 87:\penalty0 56--73, 2014.
\newblock \doi{10.1016/j.finel.2014.04.011}.

\bibitem[King et~al.(2021)King, Fleming, King, Mart{\'\i}nez-Tossas, Bay, Mudafort, and Simley]{king2021}
Jennifer King, Paul Fleming, Ryan King, Luis~A. Mart{\'\i}nez-Tossas, Christopher~J. Bay, Rafael Mudafort, and Eric Simley.
\newblock Control-oriented model for secondary effects of wake steering.
\newblock \emph{Wind Energy Science}, 6\penalty0 (3):\penalty0 701--714, 2021.
\newblock \doi{10.5194/wes-6-701-2021}.

\bibitem[Kodiyalam et~al.(2004)Kodiyalam, Yang, Gu, and Tho]{kodiyalam2004vehicle}
S.~Kodiyalam, R.~J. Yang, L.~Gu, and C.-H. Tho.
\newblock {Multidisciplinary Design Optimization of a Vehicle System in a Scalable, High Performance Computing Environment}.
\newblock \emph{Structural and Multidisciplinary Optimization}, 26\penalty0 (3--4):\penalty0 256--263, 2004.
\newblock \doi{10.1007/s00158-003-0343-2}.

\bibitem[Kong et~al.(2026)Kong, Jiang, Qu, Ouyang, Zeng, Guo, Li, Li, Fan, Zheng, Jing, Zhang, Liang, Kim, Yang, Zhou, Li, Zheng, Ying, Zheng, Wang, Zhao, Qin, Wu, Liang, Zhao, and Wang]{frontieror}
Minwei Kong, Chonghe Jiang, Ao~Qu, Wenbin Ouyang, Zhaoming Zeng, Xiaotong Guo, Zhekai Li, Junyi Li, Yi~Fan, Xinshou Zheng, Xi~Jing, Yikai Zhang, Zhiwei Liang, Seonghoo Kim, Runqing Yang, Zijian Zhou, Sirui Li, Han Zheng, Wangyang Ying, Ou~Zheng, Chonghuan Wang, Jinglong Zhao, Hanzhang Qin, Cathy Wu, Paul~Pu Liang, Jinhua Zhao, and Hai Wang.
\newblock {FrontierOR: Benchmarking LLMs' Capacity for Efficient Algorithm Design in Large-Scale Optimization}, 2026.
\newblock arXiv preprint arXiv:2605.25246.

\bibitem[Kreisselmeier \& Steinhauser(1979)Kreisselmeier and Steinhauser]{kreisselmeier1979}
G.~Kreisselmeier and R.~Steinhauser.
\newblock Systematic control design by optimizing a vector performance index.
\newblock \emph{IFAC Proceedings Volumes}, 12\penalty0 (7):\penalty0 113--117, 1979.
\newblock \doi{10.1016/S1474-6670(17)65584-8}.
\newblock IFAC Symposium on Computer Aided Design of Control Systems, Zurich.

\bibitem[Kumar et~al.(2026)Kumar, Rajput, Mausam, and Krishnan]{mdgym}
Vinay Kumar, Satyendra Rajput, Mausam, and N.~M.~Anoop Krishnan.
\newblock {MDGYM: Benchmarking AI Agents on Molecular Simulations}, 2026.
\newblock arXiv preprint arXiv:2605.08941.

\bibitem[Kwon et~al.(2023)Kwon, Li, Zhuang, Sheng, Zheng, Yu, Gonzalez, Zhang, and Stoica]{vllm}
Woosuk Kwon, Zhuohan Li, Siyuan Zhuang, Ying Sheng, Lianmin Zheng, Cody~Hao Yu, Joseph~E. Gonzalez, Hao Zhang, and Ion Stoica.
\newblock Efficient memory management for large language model serving with {PagedAttention}.
\newblock In \emph{Proceedings of the 29th ACM Symposium on Operating Systems Principles (SOSP)}, pp.\  611--626, 2023.
\newblock \doi{10.1145/3600006.3613165}.

\bibitem[Lambert et~al.(2025)Lambert, Morrison, Pyatkin, Huang, Ivison, Brahman, Miranda, Liu, Dziri, Lyu, Gu, Malik, Graf, Hwang, Yang, Le~Bras, Tafjord, Wilhelm, Soldaini, Smith, Wang, Dasigi, and Hajishirzi]{lambert2024tulu3}
Nathan Lambert, Jacob Morrison, Valentina Pyatkin, Shengyi Huang, Hamish Ivison, Faeze Brahman, Lester James~V. Miranda, Alisa Liu, Nouha Dziri, Shane Lyu, Yuling Gu, Saumya Malik, Victoria Graf, Jena~D. Hwang, Jiangjiang Yang, Ronan Le~Bras, Oyvind Tafjord, Chris Wilhelm, Luca Soldaini, Noah~A. Smith, Yizhong Wang, Pradeep Dasigi, and Hannaneh Hajishirzi.
\newblock {T\"ulu 3: Pushing Frontiers in Open Language Model Post-Training}.
\newblock In \emph{Conference on Language Modeling (COLM)}, 2025.
\newblock URL \url{https://arxiv.org/abs/2411.15124}.

\bibitem[Lee et~al.(2021)Lee, Ghouse, Eslick, Laird, Siirola, Zamarripa, Gunter, Shinn, Dowling, Bhattacharyya, Biegler, Burgard, and Miller]{lee2021idaes}
Andrew Lee, Jaffer~H. Ghouse, John~C. Eslick, Carl~D. Laird, John~D. Siirola, Miguel~A. Zamarripa, Dan Gunter, John~H. Shinn, Alexander~W. Dowling, Debangsu Bhattacharyya, Lorenz~T. Biegler, Anthony~P. Burgard, and David~C. Miller.
\newblock The {IDAES} process modeling framework and model library---flexibility for process simulation and optimization.
\newblock \emph{Journal of Advanced Manufacturing and Processing}, 3\penalty0 (3):\penalty0 e10095, 2021.
\newblock \doi{10.1002/amp2.10095}.

\bibitem[Lee(2022)]{lee2022thermal}
HoSung Lee.
\newblock \emph{Thermal Design: Heat Sinks, Thermoelectrics, Heat Pipes, Compact Heat Exchangers, and Solar Cells}.
\newblock John Wiley and Sons, Hoboken, NJ, 2 edition, 2022.
\newblock \doi{10.1002/9781119686040}.

\bibitem[Lei et~al.(2017)Lei, Zhu, Guo, Liu, and Ma]{lei2017machines}
Gang Lei, Jianguo Zhu, Youguang Guo, Chengcheng Liu, and Bo~Ma.
\newblock {A Review of Design Optimization Methods for Electrical Machines}.
\newblock \emph{Energies}, 10\penalty0 (12):\penalty0 1962, 2017.
\newblock \doi{10.3390/en10121962}.

\bibitem[Li et~al.(2026)Li, Cai, Li, Ding, Hou, Nie, Han, and Wang]{oragentbench}
Jiajun Li, Mingshu Cai, Yixuan Li, Yu~Ding, Ran Hou, Guanyu Nie, Xiongwei Han, and Wanyuan Wang.
\newblock {ORAgentBench: Can LLM Agents Solve Challenging Operations Research Tasks End to End?}, 2026.
\newblock arXiv preprint arXiv:2606.19787.

\bibitem[Lienhard \& Lienhard(2019)Lienhard and Lienhard]{lienhard2020}
John~H. Lienhard, IV and John~H. Lienhard, V.
\newblock \emph{A Heat Transfer Textbook}.
\newblock Dover Publications, Mineola, NY, 5 edition, 2019.
\newblock ISBN 9780486837352.

\bibitem[Lu et~al.(2024)Lu, Lu, Lange, Foerster, Clune, and Ha]{lu2024aiscientist}
Chris Lu, Cong Lu, Robert~Tjarko Lange, Jakob Foerster, Jeff Clune, and David Ha.
\newblock {The AI Scientist: Towards Fully Automated Open-Ended Scientific Discovery}, 2024.

\bibitem[Lyness \& Moler(1967)Lyness and Moler]{lynessmoler1967}
J.~N. Lyness and C.~B. Moler.
\newblock Numerical differentiation of analytic functions.
\newblock \emph{SIAM Journal on Numerical Analysis}, 4\penalty0 (2):\penalty0 202--210, 1967.
\newblock \doi{10.1137/0704019}.

\bibitem[Martins \& Lambe(2013)Martins and Lambe]{martinslambe2013}
Joaquim R. R.~A. Martins and Andrew~B. Lambe.
\newblock {Multidisciplinary Design Optimization: A Survey of Architectures}.
\newblock \emph{AIAA Journal}, 51\penalty0 (9):\penalty0 2049--2075, 2013.
\newblock \doi{10.2514/1.J051895}.

\bibitem[Martins \& Ning(2021)Martins and Ning]{martinsning}
Joaquim R. R.~A. Martins and Andrew Ning.
\newblock \emph{Engineering Design Optimization}.
\newblock Cambridge University Press, Cambridge, UK, 2021.
\newblock ISBN 9781108833417.
\newblock \doi{10.1017/9781108980647}.
\newblock URL \url{https://doi.org/10.1017/9781108980647}.

\bibitem[{Mathematical Association of America}(2026)]{maa2026aime}
{Mathematical Association of America}.
\newblock {American Invitational Mathematics Examination (AIME)}.
\newblock MAA Invitational Competitions web page, 2026.
\newblock URL \url{https://maa.org/maa-invitational-competitions/}.
\newblock AIME~I and AIME~II, 2024--2026.

\bibitem[Mattingly(1996)]{mattingly1996}
Jack~D. Mattingly.
\newblock \emph{Elements of Gas Turbine Propulsion}.
\newblock McGraw-Hill, 1996.
\newblock ISBN 9780079121967.

\bibitem[McBride et~al.(2002)McBride, Zehe, and Gordon]{mcbride2002nasa9}
Bonnie~J. McBride, Michael~J. Zehe, and Sanford Gordon.
\newblock {NASA} {Glenn} coefficients for calculating thermodynamic properties of individual species.
\newblock Technical Report NASA/TP-2002-211556, NASA Glenn Research Center, 2002.
\newblock URL \url{https://ntrs.nasa.gov/citations/20020085330}.

\bibitem[Mellor et~al.(1991)Mellor, Roberts, and Turner]{mellor1991}
P.~H. Mellor, D.~Roberts, and D.~R. Turner.
\newblock Lumped parameter thermal model for electrical machines of {TEFC} design.
\newblock \emph{IEE Proceedings B (Electric Power Applications)}, 138\penalty0 (5):\penalty0 205--218, 1991.
\newblock \doi{10.1049/ip-b.1991.0025}.

\bibitem[Mills(1999)]{mills1999heat}
Anthony~F. Mills.
\newblock \emph{Heat Transfer}.
\newblock Prentice Hall, 2 edition, 1999.

\bibitem[Mohammadzadeh et~al.(2025)Mohammadzadeh, Hamdi, Shor, and Lejeune]{fembench}
Saeed Mohammadzadeh, Erfan Hamdi, Joel Shor, and Emma Lejeune.
\newblock {FEM-Bench: A Structured Scientific Reasoning Benchmark for Evaluating Code-Generating LLMs}, 2025.
\newblock arXiv preprint arXiv:2512.20732.

\bibitem[Molinari et~al.(2026)Molinari, Felten, Massoudi, and Fuge]{engiai}
Gioele Molinari, Florian Felten, Soheyl Massoudi, and Mark Fuge.
\newblock {EngiAI: Capability-Based Evaluation of Tool-Connected LLM Agents for Engineering Design}, 2026.
\newblock arXiv preprint arXiv:2605.19743.

\bibitem[Moran et~al.(2014)Moran, Shapiro, Boettner, and Bailey]{moran2014thermo}
Michael~J. Moran, Howard~N. Shapiro, Daisie~D. Boettner, and Margaret~B. Bailey.
\newblock \emph{Fundamentals of Engineering Thermodynamics}.
\newblock John Wiley and Sons, 8 edition, 2014.
\newblock ISBN 9781118412930.

\bibitem[Mudafort et~al.(2026)Mudafort, Bay, et~al.]{mudafort2026floris}
Rafael~M. Mudafort, Christopher~J. Bay, et~al.
\newblock {FLORIS}: Wake modeling and wind farm controls software, version 4.
\newblock Software release, Zenodo, 2026.
\newblock URL \url{https://github.com/NatLabRockies/floris}.
\newblock Version 4.6.6.

\bibitem[{National Aeronautics and Space Administration}(2016)]{nasastd7009a}
{National Aeronautics and Space Administration}.
\newblock {Standard for Models and Simulations}.
\newblock Technical Report NASA-STD-7009A, NASA Technical Standards Program, 2016.
\newblock URL \url{https://ntrs.nasa.gov/citations/20160011121}.

\bibitem[{National Oceanic and Atmospheric Administration} et~al.(1976){National Oceanic and Atmospheric Administration}, {National Aeronautics and Space Administration}, and {United States Air Force}]{usstdatm1976}
{National Oceanic and Atmospheric Administration}, {National Aeronautics and Space Administration}, and {United States Air Force}.
\newblock {U.S.} standard atmosphere, 1976.
\newblock Technical Report NOAA-S/T 76-1562 (NASA-TM-X-74335), National Oceanic and Atmospheric Administration, National Aeronautics and Space Administration, and United States Air Force, Washington, DC, 1976.
\newblock URL \url{https://ntrs.nasa.gov/citations/19770009539}.

\bibitem[Nieminen et~al.(2019)Nieminen, Laari, and Koiranen]{nieminen2019}
Harri Nieminen, Arto Laari, and Tuomas Koiranen.
\newblock {CO2} hydrogenation to methanol by a liquid-phase process with alcoholic solvents: A techno-economic analysis.
\newblock \emph{Processes}, 7\penalty0 (7):\penalty0 405, 2019.
\newblock \doi{10.3390/pr7070405}.

\bibitem[Ning \& Petch(2016)Ning and Petch]{ningpetch2016wind}
Andrew Ning and Derek Petch.
\newblock {Integrated Design of Downwind Land-Based Wind Turbines Using Analytic Gradients}.
\newblock \emph{Wind Energy}, 19\penalty0 (12):\penalty0 2137--2152, 2016.
\newblock \doi{10.1002/we.1972}.

\bibitem[Oberkampf \& Roy(2010)Oberkampf and Roy]{oberkampfroy2010}
William~L. Oberkampf and Christopher~J. Roy.
\newblock \emph{{Verification and Validation in Scientific Computing}}.
\newblock Cambridge University Press, Cambridge, UK, 2010.
\newblock ISBN 9780521113601.
\newblock \doi{10.1017/CBO9780511760396}.

\bibitem[O'Hayre et~al.(2016)O'Hayre, Cha, Colella, and Prinz]{ohayre2016}
Ryan~P. O'Hayre, Suk-Won Cha, Whitney~G. Colella, and Fritz~B. Prinz.
\newblock \emph{Fuel Cell Fundamentals}.
\newblock John Wiley and Sons, 3 edition, 2016.
\newblock ISBN 9781119113805.

\bibitem[{OpenAI}(2025)]{codexcli}
{OpenAI}.
\newblock {Codex CLI}: Lightweight coding agent that runs in your terminal.
\newblock Computer software, Apache-2.0 license, 2025.
\newblock URL \url{https://github.com/openai/codex}.
\newblock User version 0.154.0.

\bibitem[Orndorff \& Hwang(2025)Orndorff and Hwang]{orndorff2025distributed}
Nicholas~C. Orndorff and John~T. Hwang.
\newblock A distributed method for solving large-scale multidisciplinary optimization problems.
\newblock In \emph{AIAA AVIATION FORUM AND ASCEND 2025}, 2025.
\newblock \doi{10.2514/6.2025-3736}.

\bibitem[Orndorff et~al.(2023)Orndorff, Wang, Ruh, Fletcher, and Hwang]{orndorff2023powerbeaming}
Nicholas~C. Orndorff, Bingran Wang, Marius~L. Ruh, Andrew Fletcher, and John~T. Hwang.
\newblock Gradient-based sizing optimization of power-beaming-enabled aircraft.
\newblock In \emph{AIAA AVIATION 2023 Forum}, 2023.
\newblock \doi{10.2514/6.2023-4019}.

\bibitem[Orndorff et~al.(2026)Orndorff, Lupp, and Hwang]{orndorff2026distributed}
Nicholas~C. Orndorff, Christopher~A. Lupp, and John~T. Hwang.
\newblock A distributed algorithm for large-scale multidisciplinary design optimization with global constraints.
\newblock In \emph{AIAA AVIATION 2026 Forum}, 2026.
\newblock \doi{10.2514/6.2026-4500}.

\bibitem[Ortega \& Rheinboldt(1970)Ortega and Rheinboldt]{ortegarheinboldt1970}
J.~M. Ortega and W.~C. Rheinboldt.
\newblock \emph{Iterative Solution of Nonlinear Equations in Several Variables}.
\newblock Academic Press, 1970.
\newblock Reprinted as SIAM Classics in Applied Mathematics 30, 2000, isbn 9780898714616.

\bibitem[{\"O}zt{\"u}rk(2018)]{ozturk2018gp}
Berk {\"O}zt{\"u}rk.
\newblock Conceptual engineering design and optimization methodologies using geometric programming.
\newblock Master's thesis, Massachusetts Institute of Technology, Department of Aeronautics and Astronautics, 2018.
\newblock URL \url{https://dspace.mit.edu/handle/1721.1/115595}.

\bibitem[Padula et~al.(1996)Padula, Alexandrov, and Green]{padula1996mdotestsuite}
Sharon~L. Padula, Natalia Alexandrov, and Lawrence~L. Green.
\newblock {MDO} test suite at {NASA} {Langley} research center.
\newblock In \emph{6th AIAA/NASA/ISSMO Symposium on Multidisciplinary Analysis and Optimization}, 1996.
\newblock \doi{10.2514/6.1996-4028}.
\newblock AIAA Paper 96-4028.

\bibitem[Pan et~al.(2024)Pan, Wang, Neubig, Jaitly, Ji, Suhr, and Zhang]{pan2024swegym}
Jiayi Pan, Xingyao Wang, Graham Neubig, Navdeep Jaitly, Heng Ji, Alane Suhr, and Yizhe Zhang.
\newblock {Training Software Engineering Agents and Verifiers with SWE-Gym}, 2024.
\newblock ICML 2025.

\bibitem[Peri \& Campana(2003)Peri and Campana]{peri2003naval}
Daniele Peri and Emilio~F. Campana.
\newblock {Multidisciplinary Design Optimization of a Naval Surface Combatant}.
\newblock \emph{Journal of Ship Research}, 47\penalty0 (1):\penalty0 1--12, 2003.
\newblock \doi{10.5957/jsr.2003.47.1.1}.

\bibitem[Perlitz et~al.(2024)Perlitz, Gera, Arviv, Yehudai, Bandel, Shnarch, Shmueli-Scheuer, and Choshen]{perlitz2024benchbench}
Yotam Perlitz, Ariel Gera, Ofir Arviv, Asaf Yehudai, Elron Bandel, Eyal Shnarch, Michal Shmueli-Scheuer, and Leshem Choshen.
\newblock Do these {LLM} benchmarks agree? fixing benchmark evaluation with {BenchBench}, 2024.
\newblock URL \url{https://arxiv.org/abs/2407.13696}.

\bibitem[Perry \& Green(1997)Perry and Green]{perry1997}
Robert~H. Perry and Don~W. Green (eds.).
\newblock \emph{Perry's Chemical Engineers' Handbook}.
\newblock McGraw-Hill, 7 edition, 1997.
\newblock ISBN 9780070498419.

\bibitem[Poling et~al.(2001)Poling, Prausnitz, and O'Connell]{poling2001properties}
Bruce~E. Poling, John~M. Prausnitz, and John~P. O'Connell.
\newblock \emph{The Properties of Gases and Liquids}.
\newblock McGraw-Hill, 5 edition, 2001.
\newblock ISBN 9780070116825.

\bibitem[Press et~al.(2007)Press, Teukolsky, Vetterling, and Flannery]{press2007nr3}
William~H. Press, Saul~A. Teukolsky, William~T. Vetterling, and Brian~P. Flannery.
\newblock \emph{Numerical Recipes: The Art of Scientific Computing}.
\newblock Cambridge University Press, 3 edition, 2007.
\newblock ISBN 9780521880688.

\bibitem[Przemieniecki(1985)]{przemieniecki1985}
J.~S. Przemieniecki.
\newblock \emph{Theory of Matrix Structural Analysis}.
\newblock Dover Publications, 1985.
\newblock ISBN 9780486649481.
\newblock Reprint of the 1968 McGraw-Hill edition.

\bibitem[Pyrh{\"o}nen et~al.(2014)Pyrh{\"o}nen, Jokinen, and Hrabovcov{\'a}]{pyrhonen2014}
Juha Pyrh{\"o}nen, Tapani Jokinen, and Valeria Hrabovcov{\'a}.
\newblock \emph{Design of Rotating Electrical Machines}.
\newblock John Wiley and Sons, 2 edition, 2014.

\bibitem[Raibert(1986)]{raibert1986}
Marc~H. Raibert.
\newblock \emph{Legged Robots That Balance}.
\newblock MIT Press, 1986.
\newblock ISBN 9780262181174.

\bibitem[Ramamonjison et~al.(2022)Ramamonjison, Yu, Li, Li, Carenini, Ghaddar, He, Mostajabdaveh, Banitalebi-Dehkordi, Zhou, and Zhang]{nl4opt}
Rindranirina Ramamonjison, Timothy~T. Yu, Raymond Li, Haley Li, Giuseppe Carenini, Bissan Ghaddar, Shiqi He, Mahdi Mostajabdaveh, Amin Banitalebi-Dehkordi, Zirui Zhou, and Yong Zhang.
\newblock {NL4Opt} competition: Formulating optimization problems based on their natural language descriptions.
\newblock In \emph{Proceedings of the NeurIPS 2022 Competitions Track}, volume 220 of \emph{Proceedings of Machine Learning Research}, pp.\  189--203, 2022.
\newblock URL \url{https://proceedings.mlr.press/v220/ramamonjison23a.html}.

\bibitem[Raymer(2018)]{raymer2018}
Daniel~P. Raymer.
\newblock \emph{Aircraft Design: A Conceptual Approach}.
\newblock American Institute of Aeronautics and Astronautics, 6 edition, 2018.
\newblock ISBN 9781624104909.

\bibitem[Reid et~al.(1987)Reid, Prausnitz, and Poling]{reid1987properties}
Robert~C. Reid, John~M. Prausnitz, and Bruce~E. Poling.
\newblock \emph{The Properties of Gases and Liquids}.
\newblock McGraw-Hill, New York, 4 edition, 1987.
\newblock ISBN 9780070517998.

\bibitem[Rein et~al.(2024)Rein, Hou, Stickland, Petty, Pang, Dirani, Michael, and Bowman]{rein2024gpqa}
David Rein, Betty~Li Hou, Asa~Cooper Stickland, Jackson Petty, Richard~Yuanzhe Pang, Julien Dirani, Julian Michael, and Samuel~R. Bowman.
\newblock {GPQA}: A graduate-level {Google}-proof {Q\&A} benchmark.
\newblock In \emph{First Conference on Language Modeling (COLM)}, 2024.
\newblock URL \url{https://openreview.net/forum?id=Ti67584b98}.

\bibitem[Rowe(1995)]{rowe1995}
D.~M. Rowe (ed.).
\newblock \emph{{CRC} Handbook of Thermoelectrics}.
\newblock CRC Press, 1995.

\bibitem[Ruh \& Hwang(2021)Ruh and Hwang]{ruhhwang2021bem}
Marius~L. Ruh and John~T. Hwang.
\newblock Robust modeling and optimal design of rotors using blade element momentum theory.
\newblock In \emph{AIAA AVIATION 2021 Forum}, 2021.
\newblock \doi{10.2514/6.2021-2598}.
\newblock AIAA 2021-2598.

\bibitem[Ruh \& Hwang(2023)Ruh and Hwang]{lsdolab2025bladead}
Marius~L. Ruh and John~T. Hwang.
\newblock Fast and robust computation of optimal rotor designs using blade element momentum theory.
\newblock \emph{AIAA Journal}, 61\penalty0 (9):\penalty0 4096--4111, 2023.
\newblock \doi{10.2514/1.J062611}.

\bibitem[Saad(2003)]{saad2003}
Yousef Saad.
\newblock \emph{Iterative Methods for Sparse Linear Systems}.
\newblock Society for Industrial and Applied Mathematics, 2 edition, 2003.
\newblock ISBN 9780898715347.

\bibitem[Schlichting \& Gersten(2017)Schlichting and Gersten]{schlichting2017}
Hermann Schlichting and Klaus Gersten.
\newblock \emph{Boundary-Layer Theory}.
\newblock Springer, 9 edition, 2017.
\newblock ISBN 9783662529171.

\bibitem[Schmidgall et~al.(2025)Schmidgall, Su, Wang, Sun, Wu, Yu, Liu, Moor, Liu, and Barsoum]{schmidgall2025agentlab}
Samuel Schmidgall, Yusheng Su, Ze~Wang, Ximeng Sun, Jialian Wu, Xiaodong Yu, Jiang Liu, Michael Moor, Zicheng Liu, and Emad Barsoum.
\newblock {Agent Laboratory: Using LLM Agents as Research Assistants}.
\newblock In \emph{Findings of the Association for Computational Linguistics: EMNLP 2025}, pp.\  5977--6043. Association for Computational Linguistics, 2025.
\newblock \doi{10.18653/v1/2025.findings-emnlp.320}.
\newblock URL \url{https://aclanthology.org/2025.findings-emnlp.320/}.

\bibitem[Scotzniovsky \& Hwang(2026)Scotzniovsky and Hwang]{vortexad}
Luca Scotzniovsky and John Hwang.
\newblock Vortexad: A graph-based linear potential flow analysis framework for large-scale mdo.
\newblock In \emph{AIAA AVIATION 2026 Forum}, 06 2026.
\newblock \doi{10.2514/6.2026-4642}.

\bibitem[Seider et~al.(2009)Seider, Seader, Lewin, and Widagdo]{seider2009}
Warren~D. Seider, J.~D. Seader, Daniel~R. Lewin, and Soemantri Widagdo.
\newblock \emph{Product and Process Design Principles: Synthesis, Analysis and Evaluation}.
\newblock John Wiley and Sons, 3 edition, 2009.

\bibitem[Sellar et~al.(1996)Sellar, Batill, and Renaud]{sellar1996}
R.~S. Sellar, S.~M. Batill, and J.~E. Renaud.
\newblock Response surface based, concurrent subspace optimization for multidisciplinary system design.
\newblock In \emph{34th AIAA Aerospace Sciences Meeting and Exhibit}, Reno, NV, 1996.
\newblock \doi{10.2514/6.1996-714}.
\newblock URL \url{https://doi.org/10.2514/6.1996-714}.
\newblock AIAA Paper 96-0714.

\bibitem[Semenoff(1928)]{semenov1928}
N.~Semenoff.
\newblock Zur {Theorie} des {Verbrennungsprozesses}.
\newblock \emph{Zeitschrift f{\"u}r Physik}, 48\penalty0 (7--8):\penalty0 571--582, 1928.
\newblock \doi{10.1007/BF01340021}.

\bibitem[Shah \& Seku{\l}i{\'c}(2003)Shah and Seku{\l}i{\'c}]{shahsekulic2003}
Ramesh~K. Shah and Du{\v s}an~P. Seku{\l}i{\'c}.
\newblock \emph{Fundamentals of Heat Exchanger Design}.
\newblock John Wiley and Sons, 2003.
\newblock ISBN 9780471321712.
\newblock \doi{10.1002/9780470172605}.

\bibitem[Sharpe(2021)]{sharpe2021aerosandbox}
Peter~D. Sharpe.
\newblock {AeroSandbox}: A differentiable framework for aircraft design optimization.
\newblock {S.M.} thesis, Massachusetts Institute of Technology, 2021.
\newblock URL \url{https://hdl.handle.net/1721.1/140023}.

\bibitem[Shue \& Leidecker(2010)Shue and Leidecker]{shueleidecker2010}
John~L. Shue and Henning Leidecker.
\newblock Power {MOSFET} thermal instability operation characterization support.
\newblock Technical Report NASA/TM-2010-216684, NASA Langley Research Center, 2010.
\newblock URL \url{https://ntrs.nasa.gov/citations/20100014777}.

\bibitem[Sieder \& Tate(1936)Sieder and Tate]{siedertate1936}
E.~N. Sieder and G.~E. Tate.
\newblock Heat transfer and pressure drop of liquids in tubes.
\newblock \emph{Industrial and Engineering Chemistry}, 28\penalty0 (12):\penalty0 1429--1435, 1936.
\newblock \doi{10.1021/ie50324a027}.

\bibitem[Sigmund \& Petersson(1998)Sigmund and Petersson]{sigmundpetersson1998}
Ole Sigmund and Joakim Petersson.
\newblock Numerical instabilities in topology optimization: A survey on procedures dealing with checkerboards, mesh-dependencies and local minima.
\newblock \emph{Structural Optimization}, 16\penalty0 (1):\penalty0 68--75, 1998.
\newblock \doi{10.1007/BF01214002}.

\bibitem[Smith et~al.(1999)Smith, Golden, Frenklach, Moriarty, Eiteneer, Goldenberg, Bowman, Hanson, Song, Gardiner, Lissianski, and Qin]{grimech30}
Gregory~P. Smith, David~M. Golden, Michael Frenklach, Nigel~W. Moriarty, Boris Eiteneer, Mikhail Goldenberg, C.~Thomas Bowman, Ronald~K. Hanson, Soonho Song, William~C. Gardiner, Jr., Vitali~V. Lissianski, and Zhiwei Qin.
\newblock {GRI-Mech} 3.0, 1999.
\newblock URL \url{http://combustion.berkeley.edu/gri-mech/}.
\newblock Optimized detailed chemical reaction mechanism for natural gas combustion; thermodynamic data used here.

\bibitem[Sobieszczanski-Sobieski \& Haftka(1997)Sobieszczanski-Sobieski and Haftka]{sobieskihaftka1997}
Jaroslaw Sobieszczanski-Sobieski and Raphael~T. Haftka.
\newblock {Multidisciplinary Aerospace Design Optimization: Survey of Recent Developments}.
\newblock \emph{Structural Optimization}, 14\penalty0 (1):\penalty0 1--23, 1997.
\newblock \doi{10.1007/BF01197554}.

\bibitem[Sobieszczanski-Sobieski et~al.(1998)Sobieszczanski-Sobieski, Agte, and Sandusky]{ssbj}
Jaroslaw Sobieszczanski-Sobieski, Jeremy~S. Agte, and Robert~R. Sandusky, Jr.
\newblock Bi-level integrated system synthesis ({BLISS}).
\newblock Technical Report NASA/TM-1998-208715, NASA Langley Research Center, 1998.
\newblock URL \url{https://ntrs.nasa.gov/citations/19980234657}.

\bibitem[Somasekharan et~al.(2026)Somasekharan, Yue, Cao, Li, Emami, Bhargav, Acharya, Xie, and Pan]{cfdllmbench}
Nithin Somasekharan, Ling Yue, Yadi Cao, Weichao Li, Patrick Emami, Pochinapeddi~Sai Bhargav, Anurag Acharya, Xingyu Xie, and Shaowu Pan.
\newblock {CFDLLMBench}: A benchmark suite for evaluating large language models in computational fluid dynamics.
\newblock \emph{Journal of Data-centric Machine Learning Research}, 2026.
\newblock URL \url{https://arxiv.org/abs/2509.20374}.

\bibitem[Song et~al.(2026)Song, Liu, Wan, Li, Liu, Li, and Yuan]{moosebench}
Zhenghan Song, Yulong Liu, Cheng Wan, Chenjun Li, Lingfu Liu, Yunyi Li, and Congcong Yuan.
\newblock Your simulation runs but solves the wrong physics: {PDE}-grounded intent verification for {LLM}-generated multiphysics simulation code, 2026.

\bibitem[Spirito et~al.(2002)Spirito, Breglio, d'Alessandro, and Rinaldi]{spirito2002}
P.~Spirito, G.~Breglio, V.~d'Alessandro, and N.~Rinaldi.
\newblock Analytical model for thermal instability of low voltage power {MOS} and {SOA} in pulse operation.
\newblock In \emph{Proceedings of the 14th International Symposium on Power Semiconductor Devices and ICs (ISPSD)}, pp.\  269--272, 2002.
\newblock \doi{10.1109/ISPSD.2002.1016223}.

\bibitem[Springer et~al.(1991)Springer, Zawodzinski, and Gottesfeld]{springer1991}
T.~E. Springer, T.~A. Zawodzinski, and S.~Gottesfeld.
\newblock Polymer electrolyte fuel cell model.
\newblock \emph{Journal of The Electrochemical Society}, 138\penalty0 (8):\penalty0 2334--2342, 1991.
\newblock \doi{10.1149/1.2085971}.

\bibitem[Su et~al.(2026)Su, Yu, Song, Li, Mi, Tu, Zhang, and Yu]{rlvrsu}
Yi~Su, Dian Yu, Linfeng Song, Juntao Li, Haitao Mi, Zhaopeng Tu, Min Zhang, and Dong Yu.
\newblock {Crossing the Reward Bridge: Expanding Reinforcement Learning with Verifiable Rewards Across Diverse Domains}.
\newblock In \emph{Proceedings of the 64th Annual Meeting of the Association for Computational Linguistics (Volume 1: Long Papers)}, pp.\  3872--3892. Association for Computational Linguistics, 2026.
\newblock \doi{10.18653/v1/2026.acl-long.178}.
\newblock URL \url{https://aclanthology.org/2026.acl-long.178/}.

\bibitem[Sutton \& Biblarz(2017)Sutton and Biblarz]{suttonbiblarz2017}
George~P. Sutton and Oscar Biblarz.
\newblock \emph{Rocket Propulsion Elements}.
\newblock John Wiley and Sons, 9 edition, 2017.
\newblock ISBN 9781118753880.

\bibitem[{SWE-agent team}(2025)]{minisweagent}
{SWE-agent team}.
\newblock {mini-SWE-agent}.
\newblock Computer software, MIT license, 2025.
\newblock URL \url{https://github.com/SWE-agent/mini-swe-agent}.

\bibitem[Thurner et~al.(2018)Thurner, Scheidler, Sch{\"a}fer, Menke, Dollichon, Meier, Meinecke, and Braun]{thurner2018pandapower}
Leon Thurner, Alexander Scheidler, Florian Sch{\"a}fer, Jan-Hendrik Menke, Julian Dollichon, Friederike Meier, Steffen Meinecke, and Martin Braun.
\newblock pandapower---an open-source python tool for convenient modeling, analysis, and optimization of electric power systems.
\newblock \emph{IEEE Transactions on Power Systems}, 33\penalty0 (6):\penalty0 6510--6521, 2018.
\newblock \doi{10.1109/TPWRS.2018.2829021}.

\bibitem[Tian et~al.(2024)Tian, Gao, Zhang, Chen, Fan, Guo, Haas, Ji, Krongchon, Li, et~al.]{scicode}
Minyang Tian, Luyu Gao, Shizhuo~Dylan Zhang, Xinan Chen, Cunwei Fan, Xuefei Guo, Roland Haas, Pan Ji, Kittithat Krongchon, Yao Li, et~al.
\newblock {SciCode}: A research coding benchmark curated by scientists.
\newblock In \emph{Advances in Neural Information Processing Systems 37 (NeurIPS), Datasets and Benchmarks Track}, 2024.
\newblock URL \url{https://arxiv.org/abs/2407.13168}.

\bibitem[Timoshenko \& Gere(1961)Timoshenko and Gere]{timoshenkogere1961}
Stephen~P. Timoshenko and James~M. Gere.
\newblock \emph{Theory of Elastic Stability}.
\newblock McGraw-Hill, 2 edition, 1961.

\bibitem[Tso et~al.(2026)Tso, Schmittou, Huynh, and Hutchins]{constraintbench}
Joseph Tso, Preston Schmittou, Quan Huynh, and Jibran Hutchins.
\newblock {ConstraintBench: Benchmarking LLM Constraint Reasoning on Direct Optimization}, 2026.
\newblock arXiv preprint arXiv:2602.22465.

\bibitem[Varga(2000)]{varga2000}
Richard~S. Varga.
\newblock \emph{Matrix Iterative Analysis}.
\newblock Springer, 2 edition, 2000.
\newblock ISBN 9783540663218.

\bibitem[Vatistas et~al.(1991)Vatistas, Kozel, and Mih]{vatistas1991}
G.~H. Vatistas, V.~Kozel, and W.~C. Mih.
\newblock A simpler model for concentrated vortices.
\newblock \emph{Experiments in Fluids}, 11\penalty0 (1):\penalty0 73--76, 1991.
\newblock \doi{10.1007/BF00198434}.

\bibitem[Viterna \& Janetzke(1982)Viterna and Janetzke]{viterna1982}
L.~A. Viterna and D.~C. Janetzke.
\newblock Theoretical and experimental power from large horizontal-axis wind turbines.
\newblock Technical Report NASA TM-82944, DOE/NASA/20320-41, NASA Lewis Research Center / U.S. Department of Energy, 1982.

\bibitem[Wang et~al.(2023)Wang, Fu, Du, Gao, Huang, Liu, Chandak, Liu, Van~Katwyk, Deac, Anandkumar, Bergen, Gomes, Ho, Kohli, Lasenby, Leskovec, Liu, Manrai, Marks, Ramsundar, Song, Sun, Tang, Veličković, Welling, Zhang, Coley, Bengio, and Zitnik]{wang2023scientific}
Hanchen Wang, Tianfan Fu, Yuanqi Du, Wenhao Gao, Kexin Huang, Ziming Liu, Payal Chandak, Shengchao Liu, Peter Van~Katwyk, Andreea Deac, Anima Anandkumar, Karianne Bergen, Carla~P. Gomes, Shirley Ho, Pushmeet Kohli, Joan Lasenby, Jure Leskovec, Tie-Yan Liu, Arjun Manrai, Debora Marks, Bharath Ramsundar, Le~Song, Jimeng Sun, Jian Tang, Petar Veličković, Max Welling, Linfeng Zhang, Connor~W. Coley, Yoshua Bengio, and Marinka Zitnik.
\newblock {Scientific Discovery in the Age of Artificial Intelligence}.
\newblock \emph{Nature}, 620\penalty0 (7972):\penalty0 47--60, 2023.
\newblock \doi{10.1038/s41586-023-06221-2}.

\bibitem[Wang(2026)]{pufibara}
Zizhe Wang.
\newblock {Beyond Executable Models: The Pufibara Agent Harness and the Modelica Agent Workflow Benchmark for Physical System Modeling}, 2026.
\newblock arXiv preprint arXiv:2608.23653.

\bibitem[White(2006)]{white2006viscous}
Frank~M. White.
\newblock \emph{Viscous Fluid Flow}.
\newblock McGraw-Hill, 3 edition, 2006.
\newblock ISBN 9780072402315.

\bibitem[White(2011)]{white2011fluid}
Frank~M. White.
\newblock \emph{Fluid Mechanics}.
\newblock McGraw-Hill, 7 edition, 2011.

\bibitem[Williams \& Otto(1960)Williams and Otto]{williamsotto1960}
Theodore~J. Williams and Robert~E. Otto.
\newblock A generalized chemical processing model for the investigation of computer control.
\newblock \emph{Transactions of the American Institute of Electrical Engineers, Part I: Communication and Electronics}, 79\penalty0 (5):\penalty0 458--473, 1960.
\newblock \doi{10.1109/TCE.1960.6367296}.

\bibitem[Winterton(1998)]{winterton1998}
R.~H.~S. Winterton.
\newblock Where did the {Dittus} and {Boelter} equation come from?
\newblock \emph{International Journal of Heat and Mass Transfer}, 41\penalty0 (4--5):\penalty0 809--810, 1998.
\newblock \doi{10.1016/S0017-9310(97)00177-4}.

\bibitem[Wright \& Cooper(2007)Wright and Cooper]{wrightcooper2007}
Jan~R. Wright and Jonathan~E. Cooper.
\newblock \emph{Introduction to Aircraft Aeroelasticity and Loads}.
\newblock John Wiley and Sons, 2007.
\newblock ISBN 9780470858400.

\bibitem[Xiang et~al.(2024)Xiang, van Schie, Scotzniovsky, Yan, Kamensky, and Hwang]{xiang2024femo}
Ru~Xiang, Sebastiaan P.~C. van Schie, Luca Scotzniovsky, Jiayao Yan, David Kamensky, and John~T. Hwang.
\newblock Automating adjoint sensitivity analysis for multidisciplinary models involving partial differential equations.
\newblock \emph{Structural and Multidisciplinary Optimization}, 67\penalty0 (8):\penalty0 146, 2024.
\newblock \doi{10.1007/s00158-024-03847-2}.

\bibitem[Xiao et~al.(2024)Xiao, Zhang, Wu, Xu, Wang, Han, Fu, Zhong, Zeng, Song, and Chen]{chainofexperts}
Ziyang Xiao, Dongxiang Zhang, Yangjun Wu, Lilin Xu, Yuan~Jessica Wang, Xiongwei Han, Xiaojin Fu, Tao Zhong, Jia Zeng, Mingli Song, and Gang Chen.
\newblock Chain-of-experts: When {LLMs} meet complex operations research problems.
\newblock In \emph{International Conference on Learning Representations (ICLR)}, 2024.
\newblock URL \url{https://openreview.net/forum?id=HobyL1B9CZ}.

\bibitem[Yamada et~al.(2025)Yamada, Lange, Lu, Hu, Lu, Foerster, Clune, and Ha]{yamada2025aiscientistv2}
Yutaro Yamada, Robert~Tjarko Lange, Cong Lu, Shengran Hu, Chris Lu, Jakob Foerster, Jeff Clune, and David Ha.
\newblock {The AI Scientist-v2: Workshop-Level Automated Scientific Discovery via Agentic Tree Search}, 2025.

\bibitem[Yu et~al.(2026)Yu, Hatterer, Narayanan, Picard, and Ahmed]{bocode}
Rosen Ting-Ying Yu, Christophe Hatterer, Advaith Narayanan, Cyril Picard, and Faez Ahmed.
\newblock {BOCoDe: Engineering-Centered Benchmarking for Bayesian Optimization}, 2026.
\newblock arXiv preprint arXiv:2608.15073.

\bibitem[Zhang et~al.(2026)Zhang, Zhang, Wan, Zhang, Yao, Wei, Wu, and Liu]{optiverse}
Xinyu Zhang, Boxuan Zhang, Yuchen Wan, Lingling Zhang, YiXing Yao, Bifan Wei, Yaqiang Wu, and Jun Liu.
\newblock {OptiVerse: A Comprehensive Benchmark towards Optimization Problem Solving}, 2026.
\newblock arXiv preprint arXiv:2604.21510.

\bibitem[Zheng et~al.(2026)Zheng, Qiao, and Huang]{tpscalcbench}
Jinglai Zheng, Chuhan Qiao, and Haiming Huang.
\newblock {TPS-CalcBench: A Benchmark and Diagnostic Evaluation Framework for LLM Analytical Calculation Competence in Hypersonic Thermal Protection System Engineering}, 2026.
\newblock arXiv preprint arXiv:2604.17966.

\bibitem[Zhou et~al.(2026{\natexlab{a}})Zhou, Wang, He, Wu, Zou, Cheng, Xie, Liu, Zhao, Xu, Gu, and Zhao]{engibench_llm}
Xiyuan Zhou, Xinlei Wang, Yirui He, Yang Wu, Ruixi Zou, Yuheng Cheng, Yulu Xie, Wenxuan Liu, Huan Zhao, Yan Xu, Jinjin Gu, and Junhua Zhao.
\newblock {EngiBench}: A benchmark for evaluating large language models on engineering problem solving.
\newblock In \emph{Findings of the Association for Computational Linguistics: ACL 2026}, 2026{\natexlab{a}}.
\newblock URL \url{https://arxiv.org/abs/2509.17677}.

\bibitem[Zhou et~al.(2026{\natexlab{b}})Zhou, Zou, Wang, Cheng, Xu, Zhao, and Gu]{engiagent}
Xiyuan Zhou, Ruixi Zou, Xinlei Wang, Yuheng Cheng, Yan Xu, Junhua Zhao, and Jinjin Gu.
\newblock {EngiAgent: Fully Connected Coordination of LLM Agents for Solving Open-ended Engineering Problems with Feasible Solutions}, 2026{\natexlab{b}}.
\newblock International Conference on Machine Learning (ICML). arXiv preprint arXiv:2605.02289.

\bibitem[Zhu \& Xu(2026)Zhu and Xu]{modelequivbench}
Penglin Zhu and Jungang Xu.
\newblock {ModelEquivBench: Certifying Multi-Relational Evaluation of LLM-Generated Optimization Models}, 2026.
\newblock arXiv preprint arXiv:2607.29431.

\bibitem[Zimmerman et~al.(2011)Zimmerman, Murillo-S{\'a}nchez, and Thomas]{matpower2011}
Ray~D. Zimmerman, Carlos~E. Murillo-S{\'a}nchez, and Robert~J. Thomas.
\newblock {MATPOWER}: Steady-state operations, planning, and analysis tools for power systems research and education.
\newblock \emph{IEEE Transactions on Power Systems}, 26\penalty0 (1):\penalty0 12--19, 2011.
\newblock \doi{10.1109/TPWRS.2010.2051168}.

\end{thebibliography}
\appendix
\section{The problem suite}
\label{app:suite}

\paragraph{Sources of the models.} The models are ported from open-source codes (OpenMDAO, OpenAeroStruct, GEMSEO, dymos, OpenConcept, IDAES, WISDEM, FLORIS, TACS, AeroSandbox, CSDL, BladeAD, VortexAD, pyCycle, modOpt, pandapower, aframe, and femo\_alpha; \citealp{openmdao,openaerostruct,gemseo,falck2021dymos,brelje2018openconcept,lee2021idaes,dykes2024wisdem,mudafort2026floris,kennedy2014tacs,sharpe2021aerosandbox,gandarillas2024csdl,lsdolab2025bladead,vortexad,hendricks2019pycycle,joshy2026modopt,thurner2018pandapower,orndorff2023powerbeaming,xiang2024femo}). Additional models are adapted from engineering literature. Table~\ref{tab:provenance} is the provenance ledger documenting the source and number of problems for each problem family. 45 problems are adapted from an existing open package, 18 are novel formulations posed on verified physics, and 3 reproduce a published textbook problem.

\paragraph{Sources of the physics.} The governing equations, correlations and data behind the suite come from the following sources, grouped by field: canonical MDO test problems \citep{sellar1996,ssbj,padula1996mdotestsuite,williamsotto1960}; aircraft sizing, aerodynamics and aeroelasticity \citep{hoburgabbeel2014,ozturk2018gp,haghighat2012aeroservoelastic,katzplotkin2001,raymer2018,anderson1999performance,schlichting2017,white2006viscous,white2011fluid,wrightcooper2007,hodgespierce2011,bisplinghoff1955,kreisselmeier1979,vatistas1991,bhagwatleishman2002}; structures, composites and finite elements \citep{kassapoglou2013,jones1999composites,przemieniecki1985,cook2002fea,timoshenkogere1961,boleyweiner1960,en199316}; topology optimization \citep{andreassen2011top88,bendsoe1989,bendsoesigmund2003,sigmundpetersson1998}; trajectory optimization and spacecraft \citep{betts2010,hwang2014cadre,gilmore2002,usstdatm1976}; propulsion and combustion \citep{gordonmcbride1994,mcbride2002nasa9,bartz1957,mattingly1996,suttonbiblarz2017,huzelhuang1992,grimech30}; heat transfer and thermal systems \citep{incropera2011,kayslondon1984,shahsekulic2003,lienhard2020,mills1999heat,lee2022thermal,dittusboelter1930,winterton1998,gnielinski1976,siedertate1936,moran2014thermo,goldsmid2010,rowe1995}; electrochemical systems and electrical machines \citep{mellor1991,pyrhonen2014,husain2003,ohayre2016,barbir2005,springer1991,bandhauer2011}; electro-thermal stability and thermal runaway \citep{semenov1928,howergovil1974,spirito2002,shueleidecker2010}; process engineering and property data \citep{douglas1988,nieminen2019,reid1987properties,poling2001properties,perry1997,seider2009}; power systems \citep{carpentier1962,matpower2011,andersonfouad1977}; wind energy \citep{bastankhah2016,king2021,katic1986,jonkman2009nrel5mw,jonkman2010oc3,hansen2008windturbines,burton2011windhandbook,bottasso2012,viterna1982}; robotics \citep{raibert1986,digumarti2014,ha2018codesign}; and the numerical methods library components implement \citep{lynessmoler1967,press2007nr3,fritschcarlson1980,fritschbutland1984,deboor2001splines,saad2003,varga2000,ortegarheinboldt1970,gummel1964}.

\paragraph{Admission.} A problem is admitted only if the following artifacts are recorded and verified: its prompts, rubric, data card, discipline coupling if applicable, a starting (baseline) design, and a target objective.
Grading runs in five isolated environments: a base environment (NumPy, SciPy, OpenMDAO, and the T3 optimizers) serves 56 problems, and four further environments add a required external solver stack: OpenAeroStruct \citep{openaerostruct} (2 problems), a FEniCSx-based shell-analysis stack (3), BladeAD \citep{lsdolab2025bladead} (2) and VortexAD \citep{vortexad} (3). These solver stacks are open-source packages for aerostructural analysis (OpenAeroStruct), shell finite-element analysis (femo\_alpha \citep{xiang2024femo} on FEniCSx), and rotor and vortex-lattice aerodynamics (BladeAD and VortexAD). The candidate cannot import them directly (Appendix~\ref{app:sweep}) and must rebuild their physics from the prompt.

\paragraph{Re-posing and reference designs.} Every problem has been modified from its source. On 64 of the 66 problems, one model parameter is moved off its ported default, typically by 10 to 30\% across the suite, so that the reference optimum moves with it. The other two are re-posed without moving a parameter: \texttt{windfarm\_wake\_p002} through a constraint bound, and \texttt{propane\_p001} by fixing one design variable.
{\footnotesize\setlength{\tabcolsep}{4pt}
\begin{longtable}{@{}>{\raggedright\arraybackslash}p{3.3cm}c>{\raggedright\arraybackslash}p{2.1cm}>{\raggedright\arraybackslash}p{9.0cm}@{}}
\caption{Provenance ledger with one row per problem family. The columns show the number of problems in the family, their provenance classes, and the source of the physics or formulation.}
\label{tab:provenance}\\
\toprule Family & \# & Class & Source of the physics or formulation \\ \midrule
\endfirsthead
\multicolumn{4}{@{}l}{\itshape Table~\thetable{} (continued)}\\
\toprule Family & \# & Class & Source of the physics or formulation \\ \midrule
\endhead
\bottomrule
\endlastfoot
aeroservoelastic & 1 & novel & Original aeroservoelastic co-design formulation \citep{haghighat2012aeroservoelastic} \\
aerostructural\_\allowbreak{}wing\_\allowbreak{}2way & 1 & adapted & Model assembled from library components (vortex-lattice load, box-beam finite elements) \citep{katzplotkin2001,vatistas1991} \\
aerostructure & 2 & adapted & GEMSEO aerostructure tutorial problem \citep{gemseo} \\
bladead\_\allowbreak{}rotor & 2 & adapted, novel & Blade-element momentum rotor aerodynamics, BladeAD package \citep{ruhhwang2021bem,lsdolab2025bladead} \\
brachistochrone & 1 & adapted & Brachistochrone example of the dymos optimal-control package \citep{falck2021dymos,betts2010} \\
bwb\_\allowbreak{}aerostructural & 1 & novel & Original blended-wing-body aerostructural formulation \\
cadre\_\allowbreak{}downlink & 1 & adapted & Formulation on a reduced CADRE CubeSat model \citep{hwang2014cadre} \\
coolant\_\allowbreak{}loop & 1 & novel & Spacecraft thermal-control physics \citep{gilmore2002} \\
ev\_\allowbreak{}powertrain & 1 & novel & Original formulation on library components \citep{husain2003} \\
evtol\_\allowbreak{}liftcruise & 1 & novel & Original lift+cruise eVTOL sizing formulation \\
floating\_\allowbreak{}substructure & 1 & adapted & Spar optimization example of WISDEM FloatingSE \citep{dykes2024wisdem,jonkman2010oc3} \\
frame\_\allowbreak{}sizing & 1 & adapted & Cross-section sizing pattern of the aframe package \citep{orndorff2023powerbeaming} \\
grid\_\allowbreak{}opf & 3 & adapted & Alternating-current optimal power flow \citep{carpentier1962,matpower2011} on the nine-bus network of pandapower \citep{thurner2018pandapower} \\
hda\_\allowbreak{}process & 2 & adapted & HDA flowsheet example of the IDAES-PSE example set \citep{lee2021idaes} \\
heat\_\allowbreak{}exchanger & 1 & novel & Original formulation on library components \citep{incropera2011,kayslondon1984,white2011fluid} \\
heat\_\allowbreak{}pump & 1 & novel & Original formulation on library components \citep{moran2014thermo} \\
hybrid\_\allowbreak{}mission & 1 & adapted & Series-hybrid mission sizing after the OpenConcept examples \citep{brelje2018openconcept} \\
methanol\_\allowbreak{}synthesis & 1 & adapted & Methanol-synthesis example of the IDAES-PSE example set \citep{lee2021idaes} \\
openaerostruct\_\allowbreak{}wing & 2 & adapted, novel & Aerostructural analysis from OpenAeroStruct \citep{openaerostruct} \\
pemfc\_\allowbreak{}stack & 1 & novel & Original formulation on library components \citep{ohayre2016,barbir2005} \\
pmsm & 1 & adapted & Lumped-parameter machine thermal network after Mellor et al., applied to a permanent-magnet machine \citep{mellor1991} \\
propane & 1 & textbook & Propane combustion problem of the NASA MDO test suite \citep{padula1996mdotestsuite} \\
rmshell\_\allowbreak{}wing & 2 & adapted, novel & Reissner--Mindlin shell finite-element structural analysis, femo\_alpha package (FEniCSx-based) \citep{xiang2024femo} \\
robot\_\allowbreak{}hopper & 1 & novel & Original legged-hopper co-design formulation \citep{raibert1986} \\
rocket\_\allowbreak{}engine & 1 & novel & Original formulation on library components \citep{huzelhuang1992,suttonbiblarz2017} \\
rocket\_\allowbreak{}isp & 4 & adapted & Formulation on an equilibrium rocket-performance model \citep{gordonmcbride1994} \\
sellar\_\allowbreak{}mda & 1 & textbook & Sellar problem \citep{sellar1996} \\
shuttle\_\allowbreak{}reentry & 1 & adapted & Shuttle-reentry example of the dymos package \citep{falck2021dymos,betts2010} \\
simpleac & 2 & adapted & SimPleAC aircraft-sizing problem \citep{ozturk2018gp}; Reference geometric program of Hoburg and Abbeel \citep{hoburgabbeel2014} \\
solar\_\allowbreak{}uav & 1 & adapted & Solar-UAV sizing example in the AeroSandbox documentation (v4.2.10) \citep{sharpe2021aerosandbox} \\
spacecraft\_\allowbreak{}lowthrust & 1 & novel & Original low-thrust orbit-raising formulation \\
ssbj & 1 & textbook & Supersonic business jet problem \citep{ssbj} \\
starship\_\allowbreak{}landing & 1 & adapted & Starship-landing examples of the modOpt package \citep{joshy2026modopt,joshy2026modoptrepo} \\
stiffened\_\allowbreak{}panel & 1 & adapted & Stiffened-plate example of the TACS package \citep{kennedy2014tacs} \\
stw\_\allowbreak{}thickness & 1 & adapted & Published STW aerostructural benchmark model \citep{graymartins2024stw} \\
thermal\_\allowbreak{}fin & 1 & novel & Original formulation on library components \citep{incropera2011,boleyweiner1960} \\
thermoelectric\_\allowbreak{}cooler & 1 & novel & Original formulation on library components \citep{goldsmid2010,rowe1995} \\
topopt\_\allowbreak{}simp & 4 & adapted & GEMSEO topology-optimization problem \citep{gemseo,andreassen2011top88} \\
transport\_\allowbreak{}aircraft & 1 & adapted & Transport-aircraft example in the AeroSandbox documentation (v4.2.10) \citep{sharpe2021aerosandbox} \\
turbine\_\allowbreak{}aeroelastic & 1 & novel & Original aeroelastic wind-turbine rotor formulation \citep{hansen2008windturbines,burton2011windhandbook,bottasso2012} \\
turbine\_\allowbreak{}tower & 2 & adapted & Tower example of WISDEM TowerSE \citep{dykes2024wisdem,jonkman2009nrel5mw} \\
turbojet\_\allowbreak{}cycle & 2 & adapted & Turbojet example of the pyCycle package \citep{hendricks2019pycycle}, with the gas-turbine cycle method of \citet{mattingly1996} and NASA 9-coefficient thermodynamics \citep{mcbride2002nasa9}; Afterburning-turbojet example of the pyCycle package \citep{hendricks2019pycycle}, on the same cycle method \\
vortexad\_\allowbreak{}wing & 3 & adapted, novel & Vortex-lattice aerodynamics, VortexAD package \citep{vortexad} \\
williams\_\allowbreak{}otto & 1 & adapted & Reactor--separator--recycle process \citep{williamsotto1960} \\
windfarm\_\allowbreak{}wake & 3 & adapted & Layout optimization after the FLORIS examples \citep{mudafort2026floris,bastankhah2016}; Yaw-control optimization after the FLORIS examples \citep{mudafort2026floris,bastankhah2016}; Combined layout and control after the FLORIS examples \citep{mudafort2026floris,bastankhah2016} \\
wing\_\allowbreak{}beam\_\allowbreak{}sizing & 1 & adapted & Model assembled from library components \citep{hoburgabbeel2014} \\
\end{longtable}}

\section{Sweep configuration}
\label{app:sweep}
Table~\ref{tab:agents} lists the LLMs of the sweep and the coding agent each one runs in. Every LLM runs the way its vendor documents for users: in the vendor's own coding agent where it ships one, and otherwise in mini-SWE-agent \citep{minisweagent}, which works only through shell commands. The open-weight LLMs are served with vLLM \citep{vllm}, the same server in both settings. The Claude LLMs run through the Claude Code command line (version 2.1.316). To get a single-shot draw, we ask for one response with every tool turned off on the same system and task prompts as the open-weight LLMs. In the coding-agent setting, shell and file tools are enabled and web search tools are disabled. The Claude LLMs run at medium effort. In the coding-agent setting, each session starts in a sandbox that holds the task prompt and an empty module, with no internet access, and runs for at most 3600\,s. The serving configuration and the job scripts of every run are released with the harness (Appendix~\ref{app:repro}).

\begin{table}[ht]
\centering
\caption{The LLMs of the sweep and the coding agent each one runs in.}
\label{tab:agents}
\begin{tabular}{@{}lll@{}}
\toprule
LLM & Weights & Coding agent \\
\midrule
gpt-oss-120b & open & Codex CLI \citep{codexcli} \\
gemma-4-31B & open & mini-SWE-agent \\
Nemotron-3.5-Lightning-30B & open & mini-SWE-agent \\
Granite-4.2-30B & open & mini-SWE-agent \\
Claude Opus 5.5 & closed & Claude Code \citep{claudecode} \\
Claude Sonnet 5.5 & closed & Claude Code \\
Claude Haiku 5.5 & closed & Claude Code \\
\bottomrule
\end{tabular}
\end{table}

\textbf{Environments and allowed packages.} Each prompt states the environment's Python version and the packages the candidate may import (Table~\ref{tab:packages}). In both settings, candidates may import only the listed packages and may not use a GPU to test their answers. In addition to the numerical stack available in T1 and T2, candidates get optimization packages in T3 for writing their own optimizers. Packages that implement a model in the suite, such as GEMSEO, OpenAeroStruct, and VortexAD, are not importable, nor are OpenMDAO's bundled examples and tests (\texttt{openmdao.test\_suite}, \texttt{openmdao.docs}, \texttt{openmdao.*.tests}).

\begin{table}[ht]
\centering
\caption{Allowed packages and the versions listed in the prompts for each grading environment. The BladeAD and VortexAD environments offer the candidate the same packages and share a column. -- marks a package the environment does not offer.}
\label{tab:packages}
\small
\begin{tabular}{@{}lcccc@{}}
\toprule
& Base & OpenAeroStruct & BladeAD, VortexAD & Shell FEM (FEniCSx) \\
Problems & 56 & 2 & 5 & 3 \\
Python & 3.13 & 3.15 & 3.15 & 3.10 \\
\midrule
\multicolumn{5}{@{}l}{\emph{T1, T2 and T3}} \\
NumPy & 2.3.3 & 2.5.4 & 2.5.4 & 1.26.4 \\
SciPy & 1.15.2 & 1.18.1 & 1.18.1 & 1.15.3 \\
OpenMDAO & 3.45.2 & 3.45.2 & -- & 3.41.0 \\
JAX & 0.12.0.1 & 0.12.0.1 & 0.12.0.1 & 0.6.2 \\
autograd & 1.9.1 & 1.9.1 & 1.9.1 & 1.9.1 \\
SymPy & 1.14.0 & 1.14.0 & 1.14.0 & 1.14.0 \\
Numba & 0.68.1 & 0.68.1 & 0.68.1 & 0.68.1 \\
CasADi & 3.8.2 & 3.8.2 & 3.8.2 & 3.8.2 \\
CSDL-alpha & 0.1.1 & 0.1.1 & 0.1.1 & 0.0.0a2 \\
\midrule
\multicolumn{5}{@{}l}{\emph{T3 only}} \\
modOpt & 0.4.0 & -- & -- & 0.4.0 \\
pyOptSparse & 2.17.0 & -- & -- & -- \\
cyipopt & 1.7.0 & -- & -- & -- \\
NLopt & 2.11.0 & 2.11.0 & 2.11.0 & 2.7.1 \\
Optax & 0.2.9 & 0.2.9 & 0.2.9 & 0.2.9 \\
\bottomrule
\end{tabular}
\end{table}
\section{Additional results}
\label{app:moreresults}

\subsection{Scores on T1 and T2}
\label{app:t1t2}
Table~\ref{tab:t1t2} gives the scores of Section~\ref{sec:scoring} on the primal model (T1) and the derivative model (T2), for the same LLMs, draws and sessions as the leaderboard (Table~\ref{tab:leaderboard}).

\begin{table}[ht]
\centering
\caption{Scores on the primal model (T1) and the derivative model (T2), from 0 to 100. Note that there are 50 models in total, and the primal model and derivative model are unaffected by the optimization problem (T3). T1 and T2 submissions are both timed against the reference primal model per call (Section~\ref{sec:scoring}). Solved is the number of the 50 models whose answer passes (single shot gives the mean over the $k=3$ draws).}
\label{tab:t1t2}
\setlength{\tabcolsep}{4pt}
\begin{tabular}{l rr rr rr rr}
\toprule
& \multicolumn{4}{c}{Single shot ($k=3$)} & \multicolumn{4}{c}{Coding agent} \\
\cmidrule(lr){2-5}\cmidrule(lr){6-9}
& \multicolumn{2}{c}{T1} & \multicolumn{2}{c}{T2} & \multicolumn{2}{c}{T1} & \multicolumn{2}{c}{T2} \\
\cmidrule(lr){2-3}\cmidrule(lr){4-5}\cmidrule(lr){6-7}\cmidrule(lr){8-9}
Model & Score & Solved & Score & Solved & Score & Solved & Score & Solved \\
\midrule
Claude Opus 5.5 & 75.3 & 43.3/50 & \textbf{68.0} & 38.0/50 & \textbf{81.0} & 46/50 & \textbf{73.9} & 41/50 \\
Claude Sonnet 5.5 & \textbf{75.5} & 43.0/50 & 64.4 & 38.7/50 & 76.3 & 43/50 & 72.2 & 41/50 \\
Claude Haiku 5.5 & 71.8 & 40.3/50 & 61.8 & 36.0/50 & 77.4 & 44/50 & 67.7 & 39/50 \\
gemma-4-31B & 59.4 & 35.0/50 & 30.3 & 18.7/50 & 42.5 & 25/50 & 20.3 & 15/50 \\
Granite-4.2-30B & 48.2 & 28.0/50 & 22.3 & 14.3/50 & 46.3 & 27/50 & 18.6 & 13/50 \\
gpt-oss-120b & 50.7 & 30.0/50 & 22.6 & 15.7/50 & 18.1 & 11/50 & 11.9 & 8/50 \\
Nemotron-3.5-Lightning-30B & 44.7 & 25.3/50 & 16.3 & 9.7/50 & 18.3 & 11/50 & 9.3 & 6/50 \\
\bottomrule
\end{tabular}
\end{table}

\subsection{Harness self-validation by mutation}
\label{app:scoring}
The harness is validated by a mutation audit. For every task, a hand-written reference solution and a set of hand-written mutants are scored through the same checks. A mutant counts as caught only if it loads and it scores below full credit on the check it is designed to fail.

\section{Released artifacts and reproducibility}
\label{app:repro}

The harness, the 66-problem suite, the component library and the review site are released with the paper.

\paragraph{The component library.}\label{app:factory} The suite is built from a library of small, individually reviewed components. The components are proposed and drafted by a coding agent based on human-chosen sources, such as open-source packages and articles, with the principle of maximizing reusability and clarity. Each component card for human review defines equations and descriptions for prompt building as well as additional review-only justification. If a component is rejected, the agent will iterate on it using human comments until the component is approved.

\paragraph{Reproducibility Statement.} To enable reproduction of the scores, a detailed configuration for our experiments will also be published in addition to the harness and inference pipelines. This includes the mutation audits for the harness (Appendix~\ref{app:scoring}), runtree of LLM sweeps, and environment dependencies (including the five isolated environments of Appendix~\ref{app:suite}). Accompanying the paper, we release the public website and upload the datasets as well.

\end{document}